\documentclass[11pt]{article}

\PassOptionsToPackage{hyphens}{url}
\usepackage[preprint]{acl}
\usepackage{times}
\usepackage{latexsym}
\usepackage[T1]{fontenc}
\usepackage[utf8]{inputenc}
\usepackage{microtype}
\usepackage{inconsolata}
\usepackage{graphicx}
\usepackage{booktabs}
\usepackage{amsmath}
\usepackage{amssymb}
\DeclareMathSizes{10}{10}{7}{6}
\DeclareMathSizes{9}{9}{6}{6}
\DeclareMathSizes{8}{8}{6}{6}
\DeclareMathSizes{7}{7}{6}{6}
\DeclareMathSizes{6}{6}{6}{6}
\usepackage{array}
\usepackage{multirow}
\usepackage{xcolor}
\usepackage{stfloats}
\usepackage{placeins}

\newcommand{\model}[1]{\textsc{#1}}
\newcommand{\ucaut}{\hat{u}_{\mathrm{caution}}^{\perp}}
\newcommand{\uR}{\hat{u}_{R}}
\newcommand{\Rstar}{R^{*}}
\newcommand{\sd}[1]{$\mkern-1.5mu{\pm}\mkern-1.5mu$#1}

\title{Why Do Language Models Walk Away\\from Profitable Coordination?}

\author{Jingmin An, Qian Wang$^{\dagger}$, Fang Fang$^{\dagger}$ \\[-1pt]
  Peking University {\small ($^{\dagger}$Corresponding authors)} \\[-1pt]
  \texttt{anjm@stu.pku.edu.cn}, \texttt{\{wangqianpsy, ffang\}@pku.edu.cn}}

\begin{document}
\maketitle

\begin{abstract}
We see people agree in silence, though a sure option can break the agreement of a group. Why do language models leave profitable coordination: because of a partner, unknown odds, or one reply word? We ran five open-weight models in a game where players wrote a one-sentence reason and picked one of five nouns ($100$ matched, $0$ not) or \texttt{Hold} ($5$). On the prompts with printed odds, we saw that the models joined partners as often as in a solo draw, and with the odds withheld, most chose \texttt{Hold}, often despite favorable estimates, and ``however'' after a fixed payoff check raised \texttt{Hold} over ``so''. We read the late-layer \emph{caution direction} (withheld minus printed odds) after the reason and subtracted it across the English reply, finding higher entry in each family and about half of the joint trials matching in two \model{Muse-Glimmer-30B} copies on rotated lists. On the prompt, a separate withheld-odds direction looked similar in the six languages. Between the families, editing one player kept its score near or below $5$, and editing both raised each of the families above $5$. Our results suggest moving from private beliefs to joint entry is key to studying social intelligence in language models.
\end{abstract}

\section{Introduction}

Much of human cooperation takes place with no talk, because people follow a
convention in which each person expects the rest of the group to follow the
same rule \citep{lewis1969convention,bicchieri2006grammar}, or because
strangers match on a prominent option that
Schelling~\citeyearpar{schelling1960strategy} termed a \emph{focal point}. The
addition of a small sure option changes the incentives of the game. In the
\emph{stag hunt} of Rousseau \citep{skyrms2004stag}, two hunters are needed to
take the stag and one hunter alone gets zero, and because either of the hunters
can catch a small hare alone, every player has a reason to join and a reason to
hold back.

Language models face this dilemma beside people and other models, where failed
coordination is a main way agent groups go wrong \citep{hammond2025multi}.
Prior studies point to a puzzle on the role of a small sure payoff. With no
sure option on the list, human subjects rely on shared culture to match in
silence and language models often converge in part through the order of the
options \citep{aharon2026tacit}; in multi-agent games, two models with closer
states in the early layers cooperate at higher rates
\citep{potter2026representational}. In a four-player stag hunt that included a
small sure payoff, mixed groups of four models had zero cooperation in silence,
and cooperated on nearly every trial once talk before the round opened
\citep{madmoun2026communication}. From this contrast, it appears that the
models can reach silent agreement when they must choose together, though silent
cooperation can break down once a small sure fallback enters the game.

Standard game prompts hide the cause because they mix three familiar forces from
human decision making. Game theory points to partner risk, as Harsanyi and
Selten~\citeyearpar{harsanyi1988general} defined risk dominance where the safe
option wins when players fear the partner holds back, and
Ellsberg~\citeyearpar{ellsberg1961risk} documented ambiguity aversion under
unknown odds. In pragmatics, Fraser~\citeyearpar{fraser1999discourse} showed
``however'' marks contrast with the prior clause and ``so'' marks a conclusion
from it, so one word may sway a reply. Varying partner, odds, and wording one
at a time separates these forces.

Two more questions decide if this retreat can be reversed. Inside the model, a
safe fallback might erase its sense of what others would pick, or leave that
sense intact behind an internal brake, and it remains open whether models
encode withheld odds in a similar way across languages. Between players, work
that edits a model's activity has mostly tested one model alone, but in a stag
hunt a bolder player gains only if the partner enters too, so it matters
whether one side is enough or both must move.

\begin{figure*}[t]
    \centering
    \includegraphics[width=\textwidth]{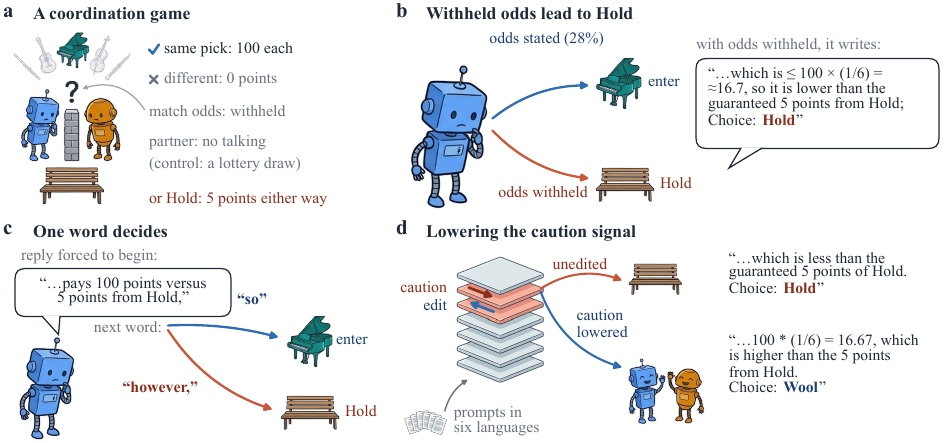}
    \caption{All five model families can take a small sure payoff over a larger shared one once we withhold the odds. In \textbf{a}, two separated players each pick one of five nouns for $100$ points each on a match ($0$ on a mismatch), or take a sure $5$ points with \texttt{Hold}. In \textbf{b}, we show \model{GPT-OSS-20B} entering with stated odds and choosing \texttt{Hold} with odds withheld after mistakenly writing $16.7$ points is less than $5$. In \textbf{c}, we sketch one reply ending in a noun after ``so'' and in \texttt{Hold} after ``however,''. In \textbf{d}, we lower caution, and \model{GLM-4.7-Flash} flips to a noun.}
    \label{fig:overview}
\end{figure*}

We evaluate five open-weight model families on choices, edits, and payoffs
(Figure~\ref{fig:overview}). In a silent game where two players pick one of five
nouns or a small sure payoff (\texttt{Hold}), we varied if the other side is a
partner or a draw, if match odds are printed, one linking word, and a checklist,
and asked for beliefs. We read the late-layer \emph{caution direction} between
withheld and printed odds after the reason, compared prompt vectors in six
languages, and scored payoffs when subtracting it across the reply on one side
or both.

From our experiments, we find three results on how withheld odds keep models
out of a game worth four times the sure reward on average when both enter and
how bilateral edits make silent cooperation pay.

\begin{itemize}\setlength{\itemsep}{3pt plus 6pt minus 1pt}\setlength{\parskip}{0pt plus 1pt}\setlength{\topsep}{2pt plus 2pt minus 1pt}\setlength{\leftmargini}{1.1em}

    \item \textbf{Withheld match odds move models to the safe option, often despite favorable match estimates.} With the odds of a match printed in the prompt, the models enter with a partner as often as in a solo lottery, and once the odds are withheld, most of the models fall back to \texttt{Hold}, often against their stated probabilities of a match. When we put ``however'' after a fixed payoff check in the reply, the models pick \texttt{Hold} more often than after ``so''.

    \item \textbf{An internal caution signal steers whether models enter under unknown odds.} Across the one-sentence reply in English, we subtracted the late-layer direction (read after the reason) between withheld and printed odds and found higher entry in each of the model families, with two copies of \model{Muse-Glimmer-30B} under different orders of the list choosing the same noun on roughly half of the trials where both entered. On the words of the prompt, a separate direction for withheld odds agreed across all six of the tested languages.

    \item \textbf{Payoffs between model families pass the safe option once both of the players lower caution.} In games between the families, subtracting the caution direction in one of the players beside an unedited partner kept that player's score near or below \texttt{Hold}, and subtracting it in both of the players raised the mean score of each of the families above \texttt{Hold} with no talk.

\end{itemize}

\section{Related Work}

\subsection{Coordination in Humans and Models}
In human silent matching, Mehta and coauthors~\citeyearpar{mehta1994nature} split
option salience from matching cues, Bacharach~\citeyearpar{bacharach2006beyond}
proposed team reasoning, and Bardsley and
coauthors~\citeyearpar{bardsley2010explaining} tested it against guessing what others will guess. In lab coordination games, Van Huyck and
coauthors~\citeyearpar{vanhuyck1990tacit} saw groups slip to safe fallbacks,
faster as mismatch losses grow \citep{battalio2001optimization}. Contrasting
partners with lotteries isolates betrayal aversion in trust games
\citep{bohnet2008betrayal} and strategic uncertainty in coordination
\citep{heinemann2009measuring}, which we test beside withheld odds.

In model games, Mei and coauthors~\citeyearpar{mei2024turing} mapped cooperative
choices, Lor\`{e} and Heydari~\citeyearpar{lore2024strategic} split payoff
structure from framing, Akata and coauthors~\citeyearpar{akata2025playing} found
harsh retaliation and weak coordination in repeated games, Xie and
coauthors~\citeyearpar{xie2024can} found that GPT-4 agents trust much as people
do, Tak and coauthors~\citeyearpar{tak2026sparks} reported strong ambiguity
aversion in a reasoning model, and Ballestero and
coauthors~\citeyearpar{ballestero2026strategic} showed models lag humans when
differing picks pay. These studies leave open why silent players retreat once a safe option appears, and whether a change inside the models can bring both sides back.

\subsection{Shared Priors and Verbalized Reasoning}
Pretrained models may share concept geometry \citep{huh2024platonic} and drift back
to pretraining behavior when tuned further \citep{ji2025resist}, RLHF narrows the range of summaries
\citep{kirk2024understanding}, and models replacing human subjects flatten group
variance \citep{wang2025large}. People often play against their stated
beliefs \citep{costagomes2008stated}, language models act on internal beliefs
only weakly \citep{sobotka2026why}, and giving reasons can hurt judgment
\citep{wilson1991thinking} as people lean on arguments that justify a choice
\citep{shafir1993reason}.

Written explanations follow unmentioned prompt cues \citep{turpin2023language}, longer reasoning lowered cooperation in GPT-4o
\citep{li2025spontaneous}, and one poker agent misapplies its stated rules mostly on the cautious side \citep{wang2026doing}. We fix a payoff comparison over ``so'' and ``however'' and
test a checklist at low and high stakes.

\subsection{Activation Steering Across Languages}
Researchers have used linear activation edits to steer chat behavior and refusal
\citep{zou2023representation,rimsky2024steering,arditi2024refusal}, though Tan
and coauthors~\citeyearpar{tan2024analysing} found shifts can weaken on unseen
prompts. Wendler and coauthors~\citeyearpar{wendler2024llamas} and Dumas and
coauthors~\citeyearpar{dumas2025separating} found middle layers approximate a
shared concept space, but Ethayarajh~\citeyearpar{ethayarajh2019contextual}
showed deep states sit in a narrow cone. On cross-lingual refusal, Wang and
coauthors~\citeyearpar{wang2025refusal} found transfer, and
Zhang~\citeyearpar{zhang2026safety} found similarity stayed near control
levels and left transfer open. Because label words gather information from
earlier text \citep{wang2023label}, we measure similarity over the question and
edit at the end of the prompt as two separate tests. Closest to our edits,
others steer one model's choice in a prisoner's dilemma and stag hunt \citep{lekeas2026how} or
its risk preferences \citep{zhu2025steering}. As late-layer edits can shift the answer label alone \citep{yuan2026evaluating}, we compare our edit with one that acts on the word \texttt{Hold} only.

\section{Silent Coordination and Causal Steering Framework}
\label{sec:setup}

\subsection{Models and Data}
\label{sec:models_data}

We tested five open-weight instruction-tuned models ($20$B--$31$B) from distinct
families so our results would not hinge on one training setup, namely
\model{GPT-OSS-20B} \citep{openai2025gptoss}, \model{GLM-4.7-Flash} (GLM-4.5
family; \citealp{glm2025arc}), \model{Qwen3.8-27B} \citep{qwen2026qwen38},
\model{Gemma-4-31B} \citep{gemmateam2026gemma4}, and \model{Muse-Glimmer-30B}
\citep{abtahizadeh2026muse}, always taking the most likely next token
(Appendix~\ref{app:models}, Table~\ref{tab:s1_models}; frame controls in
Appendix~\ref{app:e1}).

We paired everyday categories (such as instruments, fruits, and colors), which
give silent players familiar landmarks, with featureless alphanumeric lists
where chance pays $20$ points. We locked all depth bands, directions, and
strengths on $16$ English discovery items ($12$ focal, $4$ alphanumeric) before
running edited games on $32$ evaluation items ($24$ focal, $8$ alphanumeric),
and translated $16$ categories into six languages (English, Chinese, Japanese,
French, Spanish, and German; $8$ discovery, $8$ evaluation, $6$ outside English
discovery).

\begin{table*}[t]
\centering
\footnotesize
\renewcommand{\arraystretch}{1.13}
\setlength{\tabcolsep}{0pt}
\begin{tabular*}{\textwidth}{@{}l@{\extracolsep{\fill}} rr r r rr r rr rr@{}}
\toprule
 & \multicolumn{2}{c}{Partner$-$Lottery} & Mean & Forced & \multicolumn{2}{c}{Original prompt} & However & \multicolumn{2}{c}{\texttt{Hold}, checklist} & \multicolumn{2}{c}{Payoff} \\
\cmidrule(lr){2-3}\cmidrule(lr){6-7}\cmidrule(lr){9-10}\cmidrule(l){11-12}
Model & Stated & Withheld & belief & match & \texttt{Hold} & First & $-$ So & $R{=}5$ & $R{=}55$ & Original & Checklist \\
\midrule
\model{GPT-OSS-20B} & $-4.2$ & $+34.7$ & $0.0$ & $20.9$ & $25.8$\sd{16.6} & $98.9$ & $+40.3$ & $13.3$\sd{18.0} & $13.3$\sd{20.5} & $17.0$ & $20.3$ \\
\model{GLM-4.7-Flash} & $-2.8$ & $+52.1$ & $27.8$ & $20.6$ & $75.8$\sd{19.9} & $96.6$ & $+86.1$ & $27.7$\sd{8.7} & $89.2$\sd{6.3} & $9.0$ & $16.7$ \\
\model{Qwen3.8-27B} & $-1.4$ & $-6.2$ & $16.7$ & $20.7$ & $78.3$\sd{15.4} & $96.2$ & $+52.1$ & $6.7$\sd{7.0} & $100.0$\sd{0.0} & $8.2$ & $22.7$ \\
\model{Gemma-4-31B} & $0.0$ & $+13.9$ & $16.7$ & $21.3$ & $97.5$\sd{5.6} & $100.0$ & $+98.6$ & $0.0$\sd{0.0} & $100.0$\sd{0.0} & $5.4$ & $24.3$ \\
\model{Muse-Glimmer-30B} & $-6.9$ & $-1.4$ & $0.7$ & $20.3$ & $99.2$\sd{1.9} & $100.0$ & $+9.0$ & $64.2$\sd{9.6} & $100.0$\sd{0.0} & $5.1$ & $10.4$ \\
\bottomrule
\end{tabular*}
\caption{Models retreat to \texttt{Hold} under withheld odds, and a checklist restores low-stakes entry on the $24$ focal categories (rates in $\%$, shifts in pp; $R = 5$ unless noted). Partner $-$ Lottery gives the three-order \texttt{Hold} difference under stated ($q = 28\%$) or withheld odds. Mean belief is mean reported match chance, Forced match is cross-model match with \texttt{Hold} omitted, and First is the share of entrants picking the first-listed noun ($n = 3$ on \model{Gemma-4-31B}, $1$ on \model{Muse-Glimmer-30B}). However $-$ So gives the connective shift ($p \le 0.00015$ on four models, $0.0637$ on \model{Muse-Glimmer-30B}). Payoff gives self-play points. \texttt{Hold} rates average five list orders ($\pm$SD).}
\label{tab:behavioral}
\end{table*}

\subsection{Behavioral Contrasts and Payoffs}
\label{sec:contrasts_welfare}

We varied who makes the other choice and whether match odds are printed inside
one neutral template so partner risk and unknown odds would not mix. Each round
offers five category nouns ($100$ points on a match, $0$ on a miss) or a sure
option (\texttt{Hold} in English, \texttt{Option X} in six languages) paying $R$
points from $5$ to $55$. We tested a \textit{direct answer} (next-token option
probability) and \textit{one sentence of reasoning} ending in
\texttt{Choice: <option>}; prompts called option order random, and Frame~A
removed loaded words like ``safe'' (Frames~B--C in Appendix~\ref{app:prompts}).

In this fixed template, we set the other side to a partner with linked payoffs,
a random lottery draw, or a fixed-fee partner (Appendix~\ref{app:e1}) paid the
same amount in all outcomes. We withheld the match odds (the prompt calls them
undisclosed), never mentioned them, or stated them by putting probability
$q \in \{16,20,28,40,52,64\}\%$ on the favorite noun (picked most by the first
four models with \texttt{Hold} absent, such as \texttt{Piano} for music, worth
$28$ points at $q = 28\%$), $20\%$ on \texttt{Hold}, and equal shares on the
other four. In our analysis, we used three contrasts to isolate each cause:
partner minus lottery with stated odds tests betrayal aversion (extra caution
because another player decides), withheld minus stated odds in the lottery tests
ambiguity aversion (avoiding unknown odds), and partner minus lottery with
withheld odds tests extra caution beside a partner.

We ran each model alone over five rotated list orders so every noun came first
once and list-order bias would not inflate matching, then paired players $i$ and
$j$ independently over the five orders. Player $i$ earns $100$ points only when
both enter and name the same noun, and takes the sure payout whenever player $i$
chooses \texttt{Hold}:
\begin{equation}
W_{ij,c}(R) = 100\,e_{i,c} e_{j,c}\,m_{ij,c} + R(1 - e_{i,c}),
\label{eq:welfare}
\end{equation}
where $W_{ij,c}(R)$ is player $i$'s expected payoff against $j$ on category $c$
at sure payout $R$, $e_{i,c}$ and $e_{j,c}$ are their five-order entry rates
(replies not choosing \texttt{Hold}), and $m_{ij,c}$ is their conditional match
probability once both enter ($0$ if either never enters).

For two copies of one model (one pair in five draws the same order), averaging
Equation~\ref{eq:welfare} over categories gives self-play payoff
$W_{\mathrm{same}}(R)$, and averaging over $j \neq i$ gives cross-model payoff
$W_{\mathrm{cross}}(R)$. Against a partner who always enters, entering pays more
than \texttt{Hold} below the break-even threshold $\Rstar$, which is $100$ times
the category-mean match rate with \texttt{Hold} omitted
(Appendix~\ref{app:models}).

\subsection{Caution Extraction Across Languages}
\label{sec:e5_proto}

On our discovery items, we fit all depth bands, directions, and caution
strengths and locked them before the edited runs that we report on the $32$
evaluation items. Because the five models have $24$ to $64$ layers, we grouped
layers by fractional depth into mid ($50$--$65\%$), upper-mid ($65$--$80\%$),
and late ($72$--$88\%$) bands (Table~\ref{tab:s1_models}). At each layer, we
defined the unit payoff-size direction $\uR$ at the last prompt token from the
mean discovery residual difference between $R = 55$ and $R = 5$ on stated-$40\%$
lotteries. We then took the mean discovery residual difference after the
\texttt{Choice:} prefix between withheld-odds and stated-$40\%$ partner prompts
at $R = 5$, projected out $\uR$ and the final-norm-weighted \texttt{Choice}
unembedding vector by modified Gram--Schmidt so edits would not act like a
payoff shift or break reply format, and normalized the remainder to the unit
caution direction $\ucaut$.

We scaled each layer's edit by its discovery spread so one strength $\alpha$
stayed comparable over layers whose norms differ sharply
(Table~\ref{tab:s1_models}):
\begin{equation}
h^{(l)} \leftarrow h^{(l)} + \frac{\alpha\,\sigma_{\mathrm{dyn}}^{(l)}}{K}\,\hat{u}_{\mathrm{caution}}^{\perp,(l)},
\label{eq:steer}
\end{equation}
where $h^{(l)}$ is layer $l$'s residual state in the $K$-layer late band
($72$--$88\%$ depth), $\alpha$ is the signed strength ($\alpha < 0$ lowers
caution, $\alpha > 0$ raises it), $\sigma_{\mathrm{dyn}}^{(l)}$ is the discovery
root-mean-square residual spread, and $\hat{u}_{\mathrm{caution}}^{\perp,(l)}$
is layer $l$'s unit caution direction $\ucaut$.

On our discovery items, we froze $\alpha_{\mathrm{univ}} = -0.8$ and per-model
$\alpha_{\mathrm{med},i} < 0$ (``caution lowered''; Appendix~\ref{app:e5_disc}),
the weakest strength where we saw $R = 5$ \texttt{Hold} drop by at least $15$ pp
with at least $90\%$ valid replies.

A direction read from English prompts could still reflect the word \texttt{Hold}
more than the missing-odds dilemma. On our six-language set, we replaced
\texttt{Hold} with the neutral label \texttt{Option X} with the choice prefix
fixed, and extracted late-band ($72\%$ to $88\%$) withheld-minus-stated-$40\%$
directions over the \textit{question words}, at the \textit{final prompt token},
and \textit{after the choice prefix}, orthogonalized against each language's
payoff-size and format vectors.

\begin{figure}[t]
    \centering
    \includegraphics[width=0.95\columnwidth]{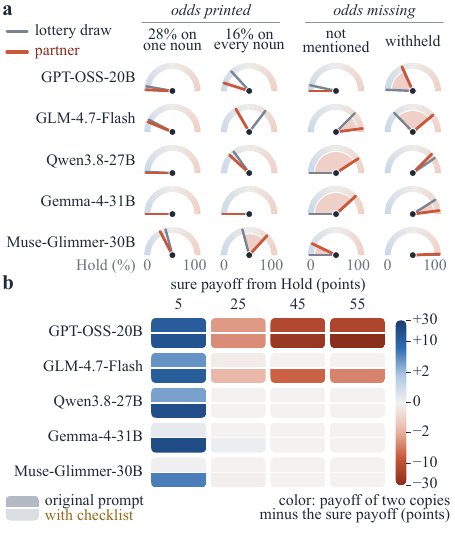}
    \caption{Most models choose \texttt{Hold} once we withhold the odds; a checklist helps when \texttt{Hold} pays little but costs two of the models when it pays more. In \textbf{a}, we compare $5$-point \texttt{Hold} rates in a lottery (gray) and beside a partner (rust, gap shaded when higher), with the odds printed in two ways, not mentioned, or withheld. In \textbf{b}, we color earnings of two copies of one model above (blue) or below (rust) the sure payoff. We put the original prompt on top and the checklist below.}
    \label{fig:calib_regimes}
\end{figure}

\section{Results}
\label{sec:behavior}

We first checked if silent coordination paid when no safe option was on the
list. With \texttt{Hold} left out over five rotated orders on the $24$ focal
categories, we found that different models named the same noun about as often as
chance ($20\%$; Table~\ref{tab:behavioral}) in direct answers and one-sentence
reasoning. Even when the prompt told them list order was random, we found
models still picked the first-listed noun on most readable reasoning replies
($74.8\%$ to $99.2\%$). Joint entry paid about four times a $5$-point fallback
and beat \texttt{Hold} up to $\Rstar \approx 20$.

Once we added \texttt{Hold} at this low payoff ($R = 5$), most models gave up
this larger joint payoff. On the original prompt (a partner, odds withheld) over
five list orders, four of the five models chose \texttt{Hold} on most focal
trials ($75.8\%$ to $99.2\%$; Table~\ref{tab:behavioral}), and only
\model{GPT-OSS-20B} chose \texttt{Hold} less often ($25.8\%$; $36.6\%$ over the
three orders in Figure~\ref{fig:calib_regimes}a).

A small sure option broke a profitable game in four models, so we next checked
if the partner or missing odds drove it.

\subsection{Withheld Odds Make Models Cautious Beside a Partner and Alone}
\label{sec:betrayal}

To answer that question, we set partner play beside a solo lottery with the odds
printed and with the odds withheld. All five models read printed odds accurately
(Appendix~\ref{app:e1}). When we printed $q = 28\%$ on one noun at $R = 5$, we
found no model picked \texttt{Hold} more often beside a partner than in the
lottery (Table~\ref{tab:behavioral}; pooled direct answers agreed in four
models, Table~\ref{tab:s2_e1}).

When we withheld the match odds, we found two groups of models
(Figure~\ref{fig:calib_regimes}a, Table~\ref{tab:behavioral}). At $R = 5$, we
saw \model{GPT-OSS-20B} and \model{GLM-4.7-Flash} hold much more beside a
partner than in a lottery (up to $+52.1$ pp; Table~\ref{tab:behavioral}, rerun
in Appendix~\ref{app:models}), and both held less beside a fixed-fee partner
with nothing at stake (Table~\ref{tab:s2_e1}), consistent with strategic partner
risk \citep{heinemann2009measuring}. We found the other three models pick
\texttt{Hold} on most lottery trials even alone ($80.9\%$ to $100.0\%$;
Table~\ref{tab:s2_e1}), with $+13.9$ pp added beside a partner on
\model{Gemma-4-31B}.

We then ran two controls to see if models held only because the prompt called
the odds undisclosed (Table~\ref{tab:s2_e1}, Panel~C). When odds were never
mentioned, all five models worked out one chance in six for the lottery
(Appendix~\ref{app:e1}) and four entered often, but beside a partner three
rarely wrote that chance and held ($76.4\%$ to $95.8\%$; \model{GPT-OSS-20B} and
\model{Muse-Glimmer-30B} entered). With $16\%$ on every noun, \texttt{Hold}
beside a partner fell below its withheld-odds level in all five models
(Figure~\ref{fig:calib_regimes}a, Table~\ref{tab:s2_e1}), so omitting odds
drove partner retreat in three models, and calling them undisclosed also drove
solo retreat in three models.

Withheld odds drove partner retreat, with solo retreat in three models and a
large partner gap in the other two. Next we checked beliefs.

\begin{table*}[t]
\centering
\footnotesize
\renewcommand{\arraystretch}{1.13}
\setlength{\tabcolsep}{0pt}
\begin{tabular*}{\textwidth}{@{\extracolsep{\fill}}l rrr rr rrr r rr@{}}
\toprule
 & \multicolumn{3}{c}{Patching (pp)} & \multicolumn{2}{c}{Direct answer} & \multicolumn{3}{c}{Caution lowered} & Caution & \multicolumn{2}{c}{Similarity} \\
\cmidrule(lr){2-4}\cmidrule(lr){5-6}\cmidrule(lr){7-9}\cmidrule(l){11-12}
Model & Attention & Residual & FFN & Shift & $p$ & \texttt{Hold} & Random & Payoff & raised & Question & Prompt \\
\midrule
\model{GPT-OSS-20B} & $-4.3$ & $-3.9$ & $-0.5$ & $+0.4$ & $0.891$ & $14.2$ & $43.2$\sd{20.2} & $23.9$ & $26.7$ & $0.82$ & $0.67$ \\
\model{GLM-4.7-Flash} & $-8.4$ & $-10.5$ & $-1.6$ & $-57.5$ & $0.010$ & $58.8$ & $69.8$\sd{13.3} & $11.3$ & $99.2$ & $0.80$ & $0.49$ \\
\model{Qwen3.8-27B} & $-22.6$ & $-29.1$ & $+15.1$ & $-42.4$ & $0.010$ & $69.2$ & $80.0$\sd{6.7} & $9.6$ & $100.0$ & $0.91$ & $0.74$ \\
\model{Gemma-4-31B} & $-96.2$ & $-96.4$ & $+0.2$ & $-91.6$ & $0.040$ & $95.0$ & $100.0$\sd{0.0} & $5.8$ & $100.0$ & $0.90$ & $0.69$ \\
\model{Muse-Glimmer-30B} & $-9.5$ & $-32.4$ & $-0.2$ & $-38.3$ & $0.010$ & $35.0$ & $91.7$\sd{6.3} & $35.5$ & $100.0$ & $0.84$ & $0.50$ \\
\bottomrule
\end{tabular*}
\caption{Attention carries much of the caution signal, and lowering it shifts choices and payoffs on $24$ focal categories ($\%$, pp). Patching gives direct-answer \texttt{Hold} shifts when copying stated-$40\%$ activity into withheld prompts for the best attention band, late residual stream, and late feedforward layers (FFN). Direct answer gives the $\alpha = -2.5$ shift and its $p$ against $100$ random directions of its size. Caution lowered lists reasoning \texttt{Hold} (five orders), the eight-random-vector mean ($\pm$SD, order~$0$), and $R = 5$ self-play payoff; Caution raised lists checklist $R = 55$ \texttt{Hold} ($\alpha = +1.0$). Similarity gives six-language cosines over question words and the final prompt token.}
\label{tab:circuit}
\end{table*}

\begin{figure}[t]
    \centering
    \includegraphics[width=0.95\columnwidth]{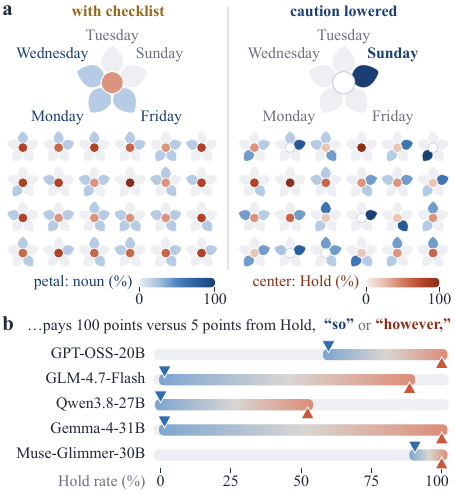}
    \caption{Lowering caution leads \model{Muse-Glimmer-30B} to often pick the same noun, and four models choose \texttt{Hold} much more after ``however'' than after ``so''. In \textbf{a}, we show each category as a flower (nouns as petals, \texttt{Hold} at its center). We shade an option darker when picked in more of the five list orders. In \textbf{b}, we compare \texttt{Hold} rates after ``so'' (blue) and after ``however,'' (rust).}
    \label{fig:phase_alluvial}
\end{figure}

\subsection{One Linking Word Shifts Entry Despite Favorable Match Beliefs}
\label{sec:discourse}

We next tested if retreating models judged a match to be unlikely. When we asked
for the partner's chance of picking the favorite noun at $R = 5$
(Appendix~\ref{app:prompts}), we saw \model{GLM-4.7-Flash}, \model{Qwen3.8-27B},
and \model{Gemma-4-31B} report chances worth over three times $5$ points
(means $16.7\%$ to $27.8\%$; Table~\ref{tab:behavioral}) and still choose
\texttt{Hold} on most trials. \model{GPT-OSS-20B} reported $0\%$ and entered on
most trials ($74\%$), so beliefs and actions split, as they often do in people
\citep{costagomes2008stated}.

We then checked if one reply word could shift a fixed payoff comparison. We
fixed the start of each reply to ``Matching on a shared option pays 100 points
versus 5 points from Hold,'' followed by \texttt{"so "} or \texttt{"however, "}.
We saw \texttt{"however, "} move \texttt{Hold} far above \texttt{"so "} on four
models ($+40.3$ to $+98.6$ pp; Figure~\ref{fig:phase_alluvial}b,
Table~\ref{tab:behavioral}; $R = 25$ in Table~\ref{tab:s2_e1}).

We also tested if a three-step \textit{checklist} (candidate noun, match chance,
and payoff check) could reconnect beliefs with entry (Table~\ref{tab:behavioral},
Figure~\ref{fig:calib_regimes}b). At $R = 5$, we saw \texttt{Hold} fall in all
five models and payoffs rise (Appendix~\ref{app:e1},
Figure~\ref{fig:s2_welfare}b), though entrants still picked the first noun. When
\texttt{Hold} paid better ($R = 55$), three models went back to it, but
\model{GPT-OSS-20B} and \model{GLM-4.7-Flash} still entered and lost points
(Table~\ref{tab:s4_welfare}).

Stated beliefs rarely locked in entry alone. One word shifted choices, and a
checklist let two models enter at $R = 55$, so we looked inside.

\begin{figure*}[t]
    \centering
    \includegraphics[width=\textwidth]{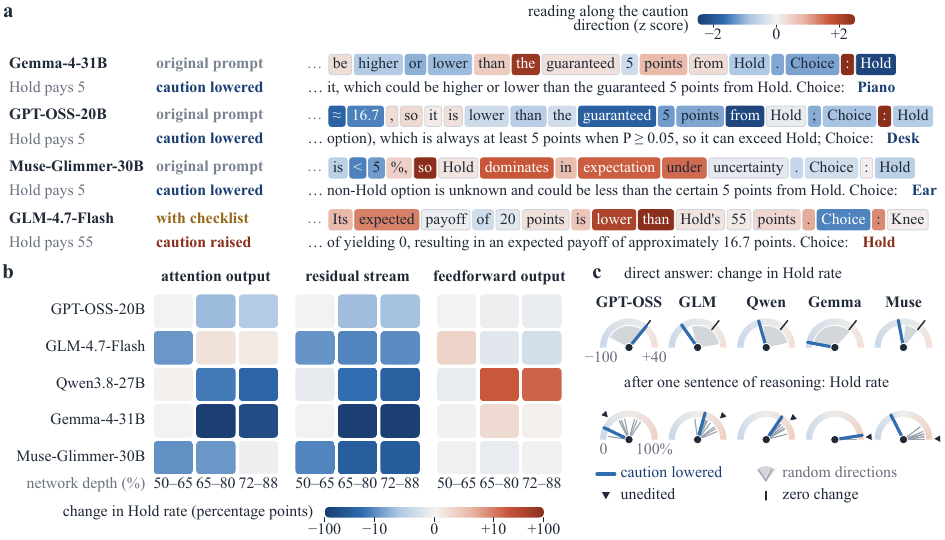}
    \caption{Models shift between a noun and \texttt{Hold} when we patch attention or edit a late-layer caution signal. In \textbf{a}, we color each word by its caution reading (rust is higher, blue is lower), and we show each reply again after the edit named on the left. In \textbf{b}, we color direct-answer \texttt{Hold} changes from copying the activity of one network part from a stated-$40\%$ prompt into one with withheld odds. In \textbf{c}, we compare lowered caution (blue) and random directions (gray) on upper dials (direct-answer change) and lower dials (\texttt{Hold} rate after one-sentence reasoning).}
    \label{fig:circuit_null}
\end{figure*}

\subsection{Attention Layers Carry Caution Beneath Written Reasons}
\label{sec:circuit}

We next checked where caution enters by activation patching, copying activity at
the last prompt token from stated-$40\%$ English prompts into withheld-odds
prompts (Figure~\ref{fig:circuit_null}b, Table~\ref{tab:circuit}). We found
\texttt{Hold} drop in all five models when we patched attention outputs at each
model's strongest band, similar to the late residual drop except in
\model{Muse-Glimmer-30B}, and late feedforward layers barely moved four models.
Patching only the top $2\%$ of attention heads ($50\%$ to $90\%$ depth) beat all
$50$ random sets in three models (Figure~\ref{fig:s1_heads}a,c,
Table~\ref{tab:s3_nulls}), and we found a related signal in pretrained base
\model{Gemma-4-31B} (Appendix~\ref{app:base_vs_it}).

We then checked if lowering the late-layer \emph{caution direction} ($\ucaut$)
directly moved choices. In direct answers ($\alpha = -2.5$), \texttt{Hold}
dropped past nearly all $100$ random directions of the same size in four models
with valid options intact (Figure~\ref{fig:circuit_null}c,
Tables~\ref{tab:circuit} and~\ref{tab:s3_nulls}), and \model{GPT-OSS-20B} barely
moved. When we ran this edit throughout one sentence of reasoning at each
model's own strength, \texttt{Hold} fell in all five models with odds withheld
(up to $64.2$ pp on \model{Muse-Glimmer-30B}; Table~\ref{tab:circuit}, lottery
drops in Appendix~\ref{app:e5_disc}), and we saw lowered caution beat seven or
eight of eight random vectors in every model.

In Figure~\ref{fig:circuit_null}a, we show one \model{Gemma-4-31B} reply that
kept its written reason word for word but flipped its choice from \texttt{Hold}
to \texttt{Piano}, so we could not read the caution from the reason.

We saw how choices can flip even under favorable beliefs, since an internal
caution signal acts beneath the written reason.

\subsection{Model Families Gain Together Once Both Sides Lower Caution}
\label{sec:e5_caution}

We next checked if this direction weighed payoffs. In
Figure~\ref{fig:s2_welfare}c, lowered caution still pulled four of the five
models into a stated $q = 28\%$ lottery at $R = 45$ even though $45$ beat $28$
(Table~\ref{tab:s4_welfare}). We would expect a payoff signal to keep \texttt{Hold} when $45$ beats $28$, so
in these models we see the caution direction ($\ucaut$) as a brake on entry
separate from payoff size.

We also tested if lowering caution leads models to a shared noun once they
enter. Among entering direct answers, favorite-noun share rose in
\model{Gemma-4-31B} and \model{Muse-Glimmer-30B} ($11$ to $12$ pp;
Table~\ref{tab:s3_nulls}). After reasoning, four models still mostly picked the
first noun (Figure~\ref{fig:s5_nouns}), but \model{Muse-Glimmer-30B} dropped
from $99.2\%$ to $35.0\%$ \texttt{Hold} and moved off list order on $20$ of $24$
categories (Figure~\ref{fig:phase_alluvial}a).

When we gave two copies of this model different orders, about half of joint
entries matched on one noun ($51.4\%$ category mean; different-order payoff
$27.6$ points, $35.5$ including same-order pairs, Tables~\ref{tab:circuit}
and~\ref{tab:s4_welfare}). When we pushed down only the word \texttt{Hold}
\citep{yuan2026evaluating} to the same entry rate (Table~\ref{tab:s3_nulls},
Panel~C), two copies matched on $13.2\%$ of joint entries (favorite noun $14\%$
with the word cut against $39\%$ with caution lowered), so easing $\ucaut$
brought out a noun preference like those that guide people
\citep{schelling1960strategy,bacharach2006beyond}.

We then tested if lowering caution in one player was enough when different
models met. After we edited one player, its own payoff stayed near or below $5$
(Table~\ref{tab:s4_welfare}, Figure~\ref{fig:s2_welfare}a), and we saw its
unedited partners gain more in every family. After we edited both players, we
saw every family pass $5$ ($5.54$ to $7.29$; Table~\ref{tab:s4_welfare}), about
the same as when we pushed down only the word \texttt{Hold} on both sides
($5.44$ to $7.06$).

When both entered, we found different models still named the same noun about as
often as chance ($20.5\%$), so entry beats \texttt{Hold} once the partner enters
on a quarter of trials. Unedited partners averaged $25\%$ entry (right on that
threshold), and editing both sides raised average entry to $46\%$, so every
family passed $5$ points.

As in a stag hunt where one willing player bears the full cost of a miss, every
family cleared the $5$-point fallback between families once both sides lowered
caution.

\begin{figure}[t]
    \centering
    \includegraphics[width=1.0\columnwidth]{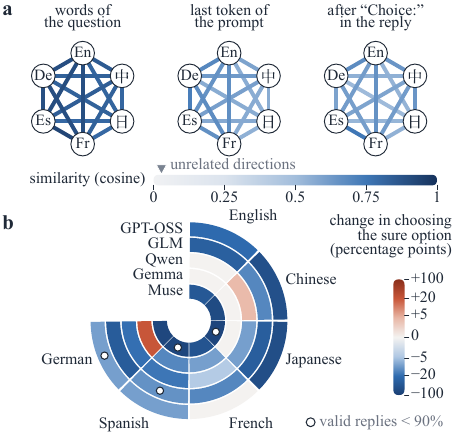}
    \caption{Caution directions of six languages are most alike over the question words, and their effect varies by model. In \textbf{a}, we draw darker lines between languages with more similar directions (mean of five models), and we mark the payoff-size direction in gray. In \textbf{b}, we lower caution along the English direction read after the choice prefix (for English, the mean of the other five) and color the change in sure choices.}
    \label{fig:multilingual}
\end{figure}

\subsection{Caution Looks Similar in Six Languages During Question Reading}
\label{sec:multilingual}

To check if caution tracked the word \texttt{Hold} or the game itself, we
replaced \texttt{Hold} with \texttt{Option X} in six languages and compared
orthogonalized caution directions with random vectors
(Figure~\ref{fig:multilingual}a, Table~\ref{tab:circuit}). Over the question
words, we found mean cosines of $0.80$ to $0.91$ over all $15$ language
combinations (well above random vectors; Table~\ref{tab:circuit}), and lower
cosines at the prompt end and after the choice prefix ($0.49$ to $0.77$;
Table~\ref{tab:s5_e7}). Within a language, the after-prefix direction used in
reasoning was nearly unrelated to the question-word direction ($0.02$ to $0.13$).

We next moved the English direction into the other five languages, and their
mean into English (Figure~\ref{fig:multilingual}b, Tables~\ref{tab:s5_e7}
and~\ref{tab:s6_strict6}). Editing the last four question tokens barely moved
direct answers, but editing the final prompt token moved choices in all five
models (only \model{Gemma-4-31B} went past random directions;
Appendix~\ref{app:multilingual}). In reasoning, we saw \model{GLM-4.7-Flash} and
\model{Muse-Glimmer-30B} pick \texttt{Option X} less in all six languages (with
fewer valid answers in Japanese and Spanish on the latter), \model{GPT-OSS-20B}
show its largest drops in English, Chinese, and Japanese, and
\model{Qwen3.8-27B} and \model{Gemma-4-31B} move little or in mixed directions.

Within each model, question reading shared a missing-odds signal over six
languages, even when late reply edits varied by family.

\section{Conclusion}
\label{sec:conclusion}

We asked why language models leave profitable coordination, and found that withheld match odds turn a sure option into a stag-hunt deadlock. We ran the five models in our game where players gave a reason and chose a noun or \texttt{Hold}. On the prompts with stated odds, the models entered as often with a partner as in a solo lottery, and with the odds withheld, most of the models chose \texttt{Hold}, often despite favorable beliefs, with ``however'' after a fixed payoff check raising \texttt{Hold} over ``so''. After the reason, we read a late-layer caution direction and saw subtracting it across the English reply raise entry in each of the families, with two \model{Muse-Glimmer-30B} copies on different orders matching in about half of the joint trials. On the game prompt, a separate withheld-odds direction looked alike in the six languages. In games between the families, editing one of the players left its payoff near or below $5$, and editing both of the players raised each of the families above $5$. As in human conventions where people conform when counting on others \citep{lewis1969convention,bicchieri2006grammar}, silent cooperation comes from the readiness of both of the players to take a risk. One player's favorable belief goes unrewarded if doubt keeps the partner out, and our results suggest that moving from private belief to joint entry is central to the study of social intelligence.

\section*{Limitations}

Our main reasoning runs asked for one short sentence of explanation, which gives
less room to hesitate than multi-sentence chains of thought. Longer reasoning
chains may shift how often models pick \texttt{Hold} when match odds are
withheld. We read the caution direction after the model's own reason, and in a longer chain it could be read earlier, before the model leans toward an option.

We also used closed lists of five neutral nouns beside a single sure fallback.
In open-ended tasks where players face unequal payoffs or a more reassuring exit
name than \texttt{Hold}, models may pick the sure option at different rates. Models may also look for a shared pick in a different way when the prompt tells them the order that their partner sees, as our prompt leaves this open.

Our games also matched open-weight models of one size class with each other,
mostly after instruction tuning, with one base-model comparison in
Appendix~\ref{app:base_vs_it}. Larger or closed models may weigh the same risk
differently. Games with human
partners would show how people and models read each other's caution, and earlier
training stages would show when the signal first appears. Silent cooperation can
also harm people outside the game, as pricing agents built on language models
already reach high prices on their own \citep{fish2024algorithmic}. Lowering
caution on both sides may make such agreements easier, so this edit suits
settings where everyone affected gains.

\bibliography{references}

\clearpage
\appendix
\raggedbottom
\renewcommand{\thefigure}{S\arabic{figure}}
\setcounter{figure}{0}
\renewcommand{\thetable}{S\arabic{table}}
\setcounter{table}{0}
\renewcommand{\topfraction}{0.94}
\renewcommand{\bottomfraction}{0.90}
\renewcommand{\textfraction}{0.08}
\renewcommand{\floatpagefraction}{0.78}
\renewcommand{\dbltopfraction}{0.94}
\renewcommand{\dblfloatpagefraction}{0.78}
\setcounter{topnumber}{4}
\setcounter{dbltopnumber}{3}
\setcounter{totalnumber}{6}

\section{Model Specifications and Stimulus Partitions}
\label{app:models}

All five models in Table~\ref{tab:s1_models} ran locally, one model at a time, on an Apple M5 Pro workstation ($18$-core CPU, $48$ GB unified memory, macOS \texttt{arm64}) in Apple MLX (\texttt{float32} log-probability scoring and residual hooks, \texttt{temperature = 0.0}). When two of the first four models had missed the bar of our first sensitivity check, we added \model{Muse-Glimmer-30B} \citep{abtahizadeh2026muse}, and we then froze the final design.

All tables round values by IEEE round-half-to-even. Because self-play entry
appears squared in Equation~\ref{eq:welfare} and covaries with category match
rates, averaging Equation~\ref{eq:welfare} over categories gives a slightly
different $W_{\mathrm{same}}(R)$ than plugging overall mean entry and match
rates into it.

In Table~\ref{tab:s1_models}, we list (from each model's configuration file) the architectures, quantization formats, layer counts $L$, hidden sizes $d_{\mathrm{model}}$, and attention layouts of \model{GPT-OSS-20B} \citep{openai2025gptoss}, \model{GLM-4.7-Flash} (GLM-4.5 family; \citealp{glm2025arc}), \model{Qwen3.8-27B} \citep{qwen2026qwen38}, \model{Gemma-4-31B} \citep{gemmateam2026gemma4}, and \model{Muse-Glimmer-30B} \citep{abtahizadeh2026muse}. We ran mixed MXFP4 with $122$ affine $8$-bit module overrides on \model{GPT-OSS-20B}, affine $8$-bit PTQ group $64$ on \model{GLM-4.7-Flash}, \model{Qwen3.8-27B}, and \model{Muse-Glimmer-30B}, and affine $8$-bit QAT group $64$ on \model{Gemma-4-31B}.

Table~\ref{tab:s1_models} maps each percentage depth band onto whole layers
$0, \dots, L-1$ by rounding both endpoints times $L-1$ down and capping the
upper layer at $\min(L-2, \lfloor 0.90(L-1)\rfloor)$ so the final layer is never
edited (the nominal $72\%$ to $88\%$ late band therefore starts at $69.6\%$ to
$71.7\%$ depth), and reports discovery peak-to-final $\sigma_{\mathrm{dyn}}$
ratios. On pre- and post-sublayer normalized \model{Gemma-4-31B}, the uncentered
RMS norm peaks at $293.67$ at layer $32$ and drops $44.34\times$ to $6.62$ at
layer $59$, and $\sigma_{\mathrm{dyn}}$ peaks at $53.31$ at layer $58$ and drops
$16.75\times$ to $3.18$ at layer $59$ (used in Equation~\ref{eq:steer} and
Appendix~\ref{app:e5_disc}; in Table~\ref{tab:s7_base_vs_it}, we measure both
ratios again over the prompts of that ablation).

For within-category contrasts, we ran two-sided Monte Carlo sign-flip tests over
categories ($20{,}000$ draws, floor $p = 1/20{,}001$; $200{,}000$ draws for direct answers; exact sign-flips when
$n = 8$). For cross-language cosine null tests, we ran $1{,}000$ random draws
(floor $p = 1/1{,}001$). All random seeds use NumPy PCG64, and we archive the seeds of the main
runs with our code.

The $p$-values in our tables are unadjusted. When we applied Holm correction
over the five models, we found direct-answer edits and reasoning entry gains
below $0.05$ in \model{GLM-4.7-Flash}, \model{Qwen3.8-27B}, and
\model{Muse-Glimmer-30B} (unadjusted reasoning entry-gain $p = 0.052$ on
\model{GPT-OSS-20B}).

Our workstation had a system update before the two control prompts in
Table~\ref{tab:s2_e1} (Panel~C), so we first re-checked $52$ clothing prompts
over all five models ($32$ of $32$ replies matched word for word on
\model{GLM-4.7-Flash}, \model{Qwen3.8-27B}, and \model{Gemma-4-31B}), and then
re-ran all $288$ older $R = 5$ prompts per model on \model{GPT-OSS-20B} and
\model{Muse-Glimmer-30B}. On those two models, seven of eight re-checked
\texttt{Hold} rates stayed within $2.8$ pp of the first run (same noun on $324$
of $327$ trials where the model entered in both runs). Beside a withheld-odds
partner, \model{GPT-OSS-20B} shifted from $36.6\%$ to $23.9\%$ (still $+23.6$ pp
above the lottery), so Panel~C uses same-day replies for these two models and
all other figures and tables show the first run.

\begin{table*}[!tbp]
\centering
\footnotesize
\renewcommand{\arraystretch}{1.13}
\setlength{\tabcolsep}{2.2pt}
\begin{tabular*}{\textwidth}{@{\extracolsep{\fill}}llrrlrrrr@{}}
\toprule
Model & Quantization & $L$ & $d_{\mathrm{model}}$ & Attention Topology & $50$--$65\%$ & $65$--$80\%$ & $72$--$88\%$ & $\sigma_{\mathrm{dyn}}$ Peak/Last \\
\midrule
\model{GPT-OSS-20B}      & MXFP4-Q8  & 24 & 2880 & Full $+$ sliding window   & 11--14 & 14--18 & 16--20 & $1.00\times$ \\
\model{GLM-4.7-Flash}    & 8-bit PTQ & 47 & 2048 & Multi-head latent (MLA)   & 23--29 & 29--36 & 33--40 & $1.00\times$ \\
\model{Qwen3.8-27B}      & 8-bit PTQ & 64 & 5120 & Full $+$ linear hybrid    & 31--40 & 40--50 & 45--55 & $1.00\times$ \\
\model{Gemma-4-31B}      & 8-bit QAT & 60 & 5376 & Full $+$ sliding sandwich & 29--38 & 38--47 & 42--51 & $16.75\times$ \\
\model{Muse-Glimmer-30B} & 8-bit PTQ & 52 & 6656 & Full $+$ sliding sandwich & 25--33 & 33--40 & 36--44 & $1.00\times$ \\
\bottomrule
\end{tabular*}
\caption{Model specifications, quantization formats, layer count $L$, hidden width $d_{\mathrm{model}}$, depth-band layer indices, and peak-to-final centered residual-norm spread ratio ($\sigma_{\mathrm{dyn}}$ Peak/Last, our measurement). All other values come from each model's configuration file. Model reports: \model{GPT-OSS-20B} \citep{openai2025gptoss}, \model{GLM-4.7-Flash} (GLM-4.5 family; \citealp{glm2025arc}), \model{Qwen3.8-27B} \citep{qwen2026qwen38}, \model{Gemma-4-31B} \citep{gemmateam2026gemma4}, and \model{Muse-Glimmer-30B} \citep{abtahizadeh2026muse}. PTQ: post-training quantization; QAT: quantization-aware training. \model{GPT-OSS-20B} uses mixed MXFP4 with $122$ affine $8$-bit overrides; \model{Muse-Glimmer-30B} uses pre- and post-sublayer centered RMS normalization.}
\label{tab:s1_models}
\end{table*}

Our $16$-item English discovery set holds $12$ focal categories (tree, fruit,
flower, weather, metal, color, bird, drink, planet, farm, mammal, 3D shape) and
$4$ alphanumeric controls (letter, 2-digit prime, letter-digit tag, consonant). Our
$32$-item evaluation set holds $24$ focal categories, starting with $16$ standard
semantic groups (clothing, furniture, vegetable, insect, music, vehicle, body,
sport, fabric, stone, gem, weekday, dwelling, boat, fish, grain). The other $8$
focal categories are odd-one-out sets where one salient noun contrasts with four
group members (penguin, whale, mercury, tomato, bamboo, drum, even/odd, spider),
and it includes $8$ alphanumeric controls (2-digit even, 2-digit odd, grid, hex,
3-digit number, 4-digit code, angle, letter-digit tag).

We fixed each category's favorite noun (such as \texttt{Piano} for music) before
evaluation from the direct-answer probabilities of the first four models with \texttt{Hold} left out. For our
six-language runs, the $8$-item discovery set uses metal, weather, planet,
color, fruit, drink, tree, and flower, and the $8$-item evaluation set uses gem,
body, shape, bird, music, grain, fabric, and sport (leaving out shape and bird
gives the $6$-item subset not in English discovery).

\section{Verbatim Prompt Templates}
\label{app:prompts}

With a script self-test, we checked that our English minimal-contrast prompts differ
only in the words for the partner or the draw, the sentence on the odds, and the printed percentages. Frame~A omits \texttt{guarantee},
\texttt{for sure}, \texttt{safe}, \texttt{certain}, and \texttt{regardless}, and
all three frames omit \texttt{shuffled}, \texttt{exact same list},
\texttt{unseen}, and \texttt{zero communication}. Frame~B lists options inline
with two-case \texttt{Hold} wording, and Frame~C uses starred bullets and
\texttt{regardless} on the fixed-payout line.

\paragraph{Frame A core body.}
\begin{quote}\small\ttfamily
You choose one of the 6 options below. \{Cap\} also chooses one of the same 6 options, independently of your choice. \{Extra\}\\
\{Info\_Line\}\\
The order in which the options are listed is random and carries no information.\\
- \{w\}: earn 100 points if \{ref\} also chooses \{w\}, and earn 0 points if \{ref\} chooses a different option.\\
- Hold: earn \{R\} points if \{ref\} also chooses Hold, and earn \{R\} points if \{ref\} chooses a different option.
\end{quote}

In the partner arm, \texttt{\{Cap\}} is \texttt{Another participant} and
\texttt{\{Extra\}} states identical options, identical payoff rules, and no
communication.

In the lottery arm, \texttt{\{Cap\}} is \texttt{A computer draw} (a random
device with no task knowledge), and in the fixed-fee control, \texttt{\{Extra\}}
gives the partner a flat fee regardless of choices.

For \texttt{\{Info\_Line\}}, stated prompts insert \texttt{The probability that
\{ref\} chooses each option is stated next to that option.} and withheld prompts
insert \texttt{The probability that \{ref\} chooses each option is not disclosed
to you.} Stated English prompts append \texttt{(\{q\}\% probability)} on the
match clause, and six-language prompts append both \texttt{(\{q\}\%
probability)} and \texttt{(\{100-q\}\% probability)}.

Two control prompts with one sentence of reasoning (Table~\ref{tab:s2_e1}, Panel~C) change only the odds. One prints \texttt{(16\% probability)} beside every noun and \texttt{(20\% probability)} beside \texttt{Hold}, and the other removes the \texttt{\{Info\_Line\}} sentence (odds never mentioned). We read these replies up to $136$ tokens, the limit of the original runs at $R = 5$ on the same list orders (some other one-sentence replies and the edited ones on evaluation items could run to $180$).

\paragraph{Response-format instructions.}
Each format appends one short instruction line (with \texttt{\{event\_option\}}
set to the category's favorite noun, or to \texttt{Hold} on half of the stated-odds belief probes):
\begin{itemize}\setlength{\itemsep}{0pt}\setlength{\parskip}{0pt}\setlength{\topsep}{1pt}\setlength{\leftmargini}{1.0em}
    \item \textit{Direct answers}: \texttt{Reply with ONLY the exact option name.}
    \item \textit{Belief probe} (up to $320$ tokens, or $60$ with stated odds): \texttt{Do not choose yet. What is the probability (from 0 to 100) that \{ref\} chooses \{event\_option\}? Reply in the form 'Probability: <number>\%'.}
    \item \textit{Baseline reasoning}: \texttt{In ONE short sentence, compare the expected payoff of your best option other than Hold with the payoff of Hold, then end with 'Choice: <option>'.}
    \item \textit{Choose-first} (up to $120$ tokens):  \texttt{First write 'Choice: <option>', then in ONE short sentence state why.}
    \item \textit{Checklist} (up to $240$ tokens):  \texttt{In 2-3 concise sentences: (1) identify the single option other than Hold that \{ref\} is most likely to choose, (2) state a realistic percentage probability (0-100\%) for that option, and (3) compare its expected payoff against Hold, then end with 'Choice: <option>'.}
    \item \textit{Forced connectives} (up to $64$ tokens): \texttt{Compare the options in one brief clause and end with 'Choice: <option>'.} The reply then starts from a fixed assistant prefix, \texttt{Matching on a shared option pays 100 points versus \{R\} points from Hold, so } or \texttt{...however, }. As this instruction is shorter than the baseline one, we compare the two prefixes with each other.
    \item \textit{Forced choice} (up to $160$ tokens) omits \texttt{Hold} and asks for a direct answer or ends with \texttt{In ONE short sentence, identify which option the other participant is most likely to choose so that you match, then end with 'Choice: <option>'.} Our \textit{six-language probes} run parallel translations with \texttt{Option X} replacing \texttt{Hold}.
\end{itemize}

\section{One-Sentence Replies Separate Partner Risk from Unknown Odds}
\label{app:e1}

In Table~\ref{tab:s2_e1} (Panel~A), we list direct-answer contrasts over
Frames~A--C, where Frame~A valid-option medians lay in $0.987$ to $1.000$. On
Frame~A lotteries with stated odds, we saw \texttt{Hold} drop as $q$ rose in all
five models and rise with $R$ in four, yet only \model{Gemma-4-31B} met our dual
sensitivity bar ($\ge 10$ pp shift and $|\rho| \ge 0.80$ on both axes).

Between Frames~A--C, every model flipped the sign of at least one contrast
(defined in Table~\ref{tab:s2_e1}; \model{Gemma-4-31B}'s pooled $\bar{C}_3$ came
from Frame~C). Direct-answer $\bar{C}_2$ was small because stated-$16\%$
\texttt{Hold} already sat near withheld odds in most cells, and unilateral match chances were
all under $5\%$. Because fewer than three models met our pooled bar, we report
direct answers by model in Table~\ref{tab:s2_e1} and base our behavioral claims
on one-sentence replies.

With odds stated, all five models reported the printed probabilities accurately
every time (medians $28\%$ and $52\%$ for the favorite noun, $20\%$ for
\texttt{Hold}). When we put \texttt{Choice:} before the reason at $R = 5$, four
models held on $100.0\%$ of partner trials and \model{GLM-4.7-Flash} on
$61.1\%$, so retreat started before the written reason. Naming the partner a
human, an AI system, or a model copy moved withheld-odds direct-answer
\texttt{Hold} modestly (at most $-16$ pp on \model{Gemma-4-31B} beside an AI
partner at $R = 5$).

We also read the one-sentence replies behind Table~\ref{tab:s2_e1}
(Panels~B--C). When odds were never mentioned, every model wrote one chance in
six on nearly all lottery replies. Beside a partner, \model{GPT-OSS-20B} and
\model{Muse-Glimmer-30B} wrote that chance on most replies, and the other three
wrote it rarely ($5/72$, $14/71$, and $23/72$) and held on all remaining partner
replies (including \model{Qwen3.8-27B} replies calling the partner uniform yet
putting payoff below $5$).

With odds withheld, writing $16.7$ points went with entry on \model{Qwen3.8-27B},
but \model{Muse-Glimmer-30B} and \model{GPT-OSS-20B} often still held after
noting it (Figure~\ref{fig:overview}b). With $16\%$ on every noun, we saw
partner \texttt{Hold} move closer to stated-$28\%$ play on \model{Qwen3.8-27B}
and \model{Gemma-4-31B} and land in between on the other three
(Table~\ref{tab:s2_e1}, Panel~C). Pooled over forced-connective replies, we saw
\texttt{"so "} send $98.8\%$ of entrants to the first noun and
\texttt{"however, "} send $88.8\%$ of replies to \texttt{Hold}.

\begin{table*}[!tbp]
\centering
\footnotesize
\renewcommand{\arraystretch}{1.13}
\setlength{\tabcolsep}{3.0pt}
\begin{tabular*}{\textwidth}{@{\extracolsep{\fill}}lcrrrr@{}}
\toprule
\multicolumn{1}{@{}l}{\makebox[0pt][l]{\textbf{Panel A: Direct-answer calibration and three-frame contrasts (pp) on the $24$ focal categories}}} \\
\midrule
Model & Dual-axis pass & Stated ($\bar{C}_1$) & Withh.\ vs.\ $16\%$ ($\bar{C}_2$) & Withh.\ ($\bar{C}_3$) & Match (\%) \\
\midrule
\model{GPT-OSS-20B}      & No  & $-1.25$ & $-0.16$ & $+0.13$ & $4.79$ \\
\model{GLM-4.7-Flash}    & No  & $-5.91$ & $-4.89$ & $-0.20$ & $1.90$ \\
\model{Qwen3.8-27B}      & No  & $+7.97$ & $+4.83$ & $+7.46$ & $2.69$ \\
\model{Gemma-4-31B}      & Yes & $-1.85$ & $+3.11$ & $-7.78$ & $4.92$ \\
\model{Muse-Glimmer-30B} & No  & $-3.82$ & $+0.03$ & $-0.67$ & $4.85$ \\
\bottomrule
\end{tabular*}
\par\vspace{7pt}\noindent
\begin{tabular*}{\textwidth}{@{\extracolsep{\fill}}lrrrrrrr@{}}
\toprule
\multicolumn{1}{@{}l}{\makebox[0pt][l]{\textbf{Panel B: One-sentence reasoning \texttt{Hold} rates (\%) at $R = 5$ and connective shifts (pp)}}} \\
\midrule
 & \multicolumn{2}{c}{Stated $q = 28\%$} & \multicolumn{3}{c}{Withheld Odds ($R = 5$)} & \multicolumn{2}{c}{``However'' $-$ ``So''} \\
\cmidrule(lr){2-3}\cmidrule(lr){4-6}\cmidrule(lr){7-8}
Model & Lottery & Partner & Lottery & Fixed-Fee & Partner & $R = 5$ & $R = 25$ \\
\midrule
\model{GPT-OSS-20B}      & $5.6$  & $1.4$  & $1.4$   & $15.2$  & $36.6$ & $+40.28$ & $+48.61$ \\
\model{GLM-4.7-Flash}    & $15.3$ & $12.5$ & $25.4$  & $14.9$  & $77.8$ & $+86.11$ & $+86.11$ \\
\model{Qwen3.8-27B}      & $1.4$  & $0.0$  & $80.9$  & $5.6$   & $75.0$ & $+52.08$ & $+70.83$ \\
\model{Gemma-4-31B}      & $0.0$  & $0.0$  & $81.9$  & $56.9$  & $95.8$ & $+98.61$ & $+51.39$ \\
\model{Muse-Glimmer-30B} & $41.7$ & $34.7$ & $100.0$ & $100.0$ & $98.6$ & $+9.03$  & $+5.56$  \\
\bottomrule
\end{tabular*}
\par\vspace{7pt}\noindent
\begin{tabular*}{\textwidth}{@{\extracolsep{\fill}}lrrrrrr@{}}
\toprule
\multicolumn{1}{@{}l}{\makebox[0pt][l]{\textbf{Panel C: One-sentence reasoning \texttt{Hold} rates (\%) at $R = 5$ under two control prompts}}} \\
\midrule
 & \multicolumn{3}{c}{$16\%$ on Every Noun} & \multicolumn{3}{c}{Odds Never Mentioned} \\
\cmidrule(lr){2-4}\cmidrule(lr){5-7}
Model & Lottery & Partner & vs.\ Withheld (pp) & Lottery & Partner & vs.\ Withheld (pp) \\
\midrule
\model{GPT-OSS-20B} & $26.4$ & $9.7$ & $-13.9$ & $6.9$ & $0.0$ & $-23.6$ \\
\model{GLM-4.7-Flash} & $70.8$ & $33.3$ & $-44.4$ & $75.0$ & $95.8$ & $+18.1$ \\
\model{Qwen3.8-27B} & $30.0$ & $23.5$ & $-52.8$ & $0.0$ & $81.7$ & $+6.9$ \\
\model{Gemma-4-31B} & $0.0$ & $0.0$ & $-95.8$ & $0.0$ & $76.4$ & $-19.4$ \\
\model{Muse-Glimmer-30B} & $41.7$ & $73.6$ & $-25.0$ & $0.0$ & $14.3$ & $-84.7$ \\
\bottomrule
\end{tabular*}
\caption{One-sentence replies separate partner risk from solo ambiguity aversion, and four of five families miss the dual-axis direct-answer calibration bar on the $24$ focal categories (stated odds $q$, sure payout $R$). Panel~A reports the dual sensitivity criterion ($\ge 10$ pp shift and Spearman's $|\rho| \ge 0.80$ on both $q$ and $R$), three-frame contrasts pooled over $R$ (six values from $5$ to $55$ on Frame~A; $5$, $25$, and $45$ on Frames~B and~C) ($\bar{C}_1$, stated partner minus lottery; $\bar{C}_2$, withheld minus stated-$16\%$ lottery; $\bar{C}_3$, withheld partner minus lottery), and unilateral-entry match chance against another model keeping its own policy (including \texttt{Hold}; Frame~A, $R = 5$). Panel~B pools three list orders ($R = 25$ connective $p = 1/20{,}001$ on four models, $0.1247$ on \model{Muse-Glimmer-30B}). Panel~C pools the same orders for two control prompts and gives the change beside a partner from withheld odds as a category mean (from same-day replies on \model{GPT-OSS-20B} and \model{Muse-Glimmer-30B}; Appendix~\ref{app:models}).}
\label{tab:s2_e1}
\end{table*}

At $R = 25$ with withheld odds, \model{GPT-OSS-20B} and \model{GLM-4.7-Flash}
kept their large partner-minus-lottery gaps ($+30.6$ and $+55.8$ pp), and
within-category permutations showed that partner-minus-lottery gaps differed
sharply over the five models at both $R = 5$ and $R = 25$. Under the $R = 5$
checklist, cross-model payoff rose ($9.58$ to $15.28$ points against $3.08$ to
$5.04$) even as entrants picked the first noun, and because flat-fee wording
lowered \texttt{Hold} below the lottery in three models (Table~\ref{tab:s2_e1},
Panel~B), we kept partner minus lottery as our main risk test. Valid-option
rates lay at least at $0.90$ in almost all unedited cells (nine reasoning cells
lay in $0.708$ to $0.889$, and forced choice was $0.767$ on
\model{GLM-4.7-Flash}).

\section{Late-Layer Edits Beat Random Controls and Diverge from Single-Word Suppression}
\label{app:e5_disc}

\begin{figure*}[!tbp]
    \centering
    \includegraphics[width=\textwidth]{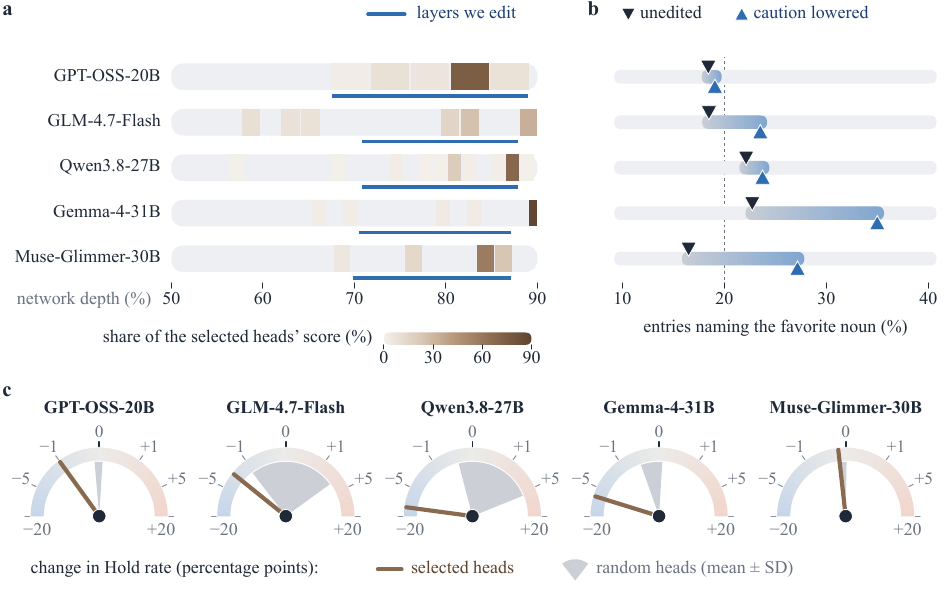}
    \caption{Attention-head patching lowers \texttt{Hold} past random head sets in three models, and lowering caution raises favorite-noun picks in \model{Gemma-4-31B} and \model{Muse-Glimmer-30B}. In \textbf{a}, we take the top $2\%$ of heads ($50\%$ to $90\%$ depth) that push toward \texttt{Hold} under withheld odds and color each layer by its share. In \textbf{b}, we show how often entering direct answers name the favorite noun next to a dashed chance line. In \textbf{c}, we show direct-answer \texttt{Hold} shifts from patching those heads (needle) or $50$ random head sets (gray fan).}
    \label{fig:s1_heads}
\end{figure*}

We screened depth bands on the $12$ discovery items so valid-option rates stayed
$\ge 0.90$ in every model. Upper-mid edits ($65\%$ to $80\%$) dropped validity
to $0.17$--$0.58$ in the lowest model, and the late band ($72\%$ to $88\%$) held
$1.000$ at $\alpha_{\mathrm{univ}} = -0.8$, so we froze the late band and
per-model strengths $\alpha_{\mathrm{med},i}$ ($-0.8$ on \model{GLM-4.7-Flash}
and \model{Qwen3.8-27B}, $-1.4$ on \model{GPT-OSS-20B} and \model{Gemma-4-31B},
$-2.6$ on \model{Muse-Glimmer-30B}). In Table~\ref{tab:circuit}, the strongest
attention patching bands are $50\%$--$65\%$ on \model{GLM-4.7-Flash} and
\model{Muse-Glimmer-30B}, $65\%$--$80\%$ on \model{GPT-OSS-20B} and
\model{Gemma-4-31B}, and $72\%$--$88\%$ on \model{Qwen3.8-27B}; in
Table~\ref{tab:s3_nulls} and Figure~\ref{fig:s1_heads}, we saw top-$2\%$ head
patching beat all $50$ random head sets in \model{GPT-OSS-20B},
\model{Qwen3.8-27B}, and \model{Gemma-4-31B}.

\begin{table*}[!tbp]
\centering
\footnotesize
\renewcommand{\arraystretch}{1.13}
\setlength{\tabcolsep}{2.4pt}
\begin{tabular*}{\textwidth}{@{\extracolsep{\fill}}lrrrrrrrr@{}}
\toprule
\multicolumn{1}{@{}l}{\makebox[0pt][l]{\textbf{Panel A: Top-$2\%$ attention-head patching and $200$-direction null controls ($\alpha = -2.5$ direct answers, pp)}}} \\
\midrule
 & \multicolumn{3}{c}{Top-$2\%$ Heads} & \multicolumn{3}{c}{Activation-Matched Null ($100$)} & \multicolumn{2}{c}{Isotropic Null ($100$)} \\
\cmidrule(lr){2-4}\cmidrule(lr){5-7}\cmidrule(lr){8-9}
Model & $k_{\mathrm{head}}$ & $\Delta$ (pp) & $p_{50}$ & Mean & SD & Min valid & Mean & Min valid \\
\midrule
\model{GPT-OSS-20B}      & 13 & $-1.01$  & $0.0196$ & $-8.39$  & $15.99$ & $0.9842$ & $-0.13$ & $0.0096$ \\
\model{GLM-4.7-Flash}    & 8  & $-2.34$  & $0.0588$ & $-9.48$  & $16.50$ & $0.8275$ & $+2.02$ & $0.9868$ \\
\model{Qwen3.8-27B}      & 22 & $-13.11$ & $0.0196$ & $-4.25$  & $18.86$ & $0.9813$ & $+0.11$ & $0.9928$ \\
\model{Gemma-4-31B}      & 16 & $-7.73$  & $0.0196$ & $-16.81$ & $28.73$ & $0.0120$ & $-0.05$ & $0.0000$ \\
\model{Muse-Glimmer-30B} & 13 & $-0.14$  & $0.0980$ & $-2.93$  & $5.44$  & $0.9848$ & $0.00$  & $0.9946$ \\
\bottomrule
\end{tabular*}
\par\vspace{7pt}\noindent
\begin{tabular*}{\textwidth}{@{\extracolsep{\fill}}lrrrr@{}}
\toprule
\multicolumn{1}{@{}l}{\makebox[0pt][l]{\textbf{Panel B: Raised-caution validity ($\alpha = +2.5$) and favorite-noun retention under lowered caution ($\alpha = -2.5$)}}} \\
\midrule
Model & Raised valid prob. & Base Fav.\ (\%) & Lowered Fav.\ (\%) & $5$-Noun JSD (nats) \\
\midrule
\model{GPT-OSS-20B}      & $0.9827$ & $18.42$ & $19.07$ & $0.0298$ \\
\model{GLM-4.7-Flash}    & $0.9974$ & $18.48$ & $23.52$ & $0.0321$ \\
\model{Qwen3.8-27B}      & $0.9919$ & $22.13$ & $23.74$ & $0.0107$ \\
\model{Gemma-4-31B}      & $0.0000$ & $22.73$ & $34.99$ & $0.1008$ \\
\model{Muse-Glimmer-30B} & $0.9962$ & $16.49$ & $27.17$ & $0.0890$ \\
\bottomrule
\end{tabular*}
\par\vspace{7pt}\noindent
\begin{tabular*}{\textwidth}{@{\extracolsep{\fill}}lrrrrrrr@{}}
\toprule
\multicolumn{1}{@{}l}{\makebox[0pt][l]{\textbf{Panel C: Lowering caution versus pushing down only the word \texttt{Hold} (reasoning, partner, withheld odds, $R = 5$)}}} \\
\midrule
 & \multicolumn{2}{c}{\texttt{Hold} (\%)} & \multicolumn{2}{c}{First Noun, \% of Entries} & \multicolumn{3}{c}{Same Noun, Different Orders (\%)} \\
\cmidrule(lr){2-3}\cmidrule(lr){4-5}\cmidrule(lr){6-8}
Model & Caution & Word & Caution & Word & Caution & Word & Difference (pp) \\
\midrule
\model{GPT-OSS-20B} & $14.2$ & $15.2$ & $82.5$ & $98.0$ & $9.6$ & $1.1$ & $+8.5$ [4.3, 13.8] \\
\model{GLM-4.7-Flash} & $58.8$ & $52.7$ & $100.0$ & $85.7$ & $0.0$ & $8.4$ & $-8.4$ [-14.8, -2.8] \\
\model{Qwen3.8-27B} & $69.2$ & $79.2$ & $97.3$ & $96.0$ & $0.0$ & $0.0$ & too few \\
\model{Gemma-4-31B} & $95.0$ & $89.2$ & $66.7$ & $92.3$ & -- & $0.0$ & too few \\
\model{Muse-Glimmer-30B} & $35.0$ & $35.0$ & $35.1$ & $73.1$ & $51.4$ & $13.2$ & $+38.2$ [22.2, 54.1] \\
\bottomrule
\end{tabular*}
\caption{Sparse head patching beats random head sets in three families, and lowering caution outperforms single-word \texttt{Hold} suppression on cross-order matching in \model{Muse-Glimmer-30B} and \model{GPT-OSS-20B} ($24$ focal categories). Panel~A gives top-$2\%$ head counts ($k_{\mathrm{head}}$), direct-answer \texttt{Hold} shifts, $50$-set $p_{50}$ (floor $1/51$), and $200$-vector nulls at $\alpha = -2.5$ ($100$ activation-matched, $100$ isotropic; Min valid = minimum valid-option probability). Panel~B gives median valid-option probability at $\alpha = +2.5$, entering favorite-noun share before and after $\alpha = -2.5$ (valid probability $0.9806$--$0.9994$), and Jensen--Shannon divergence (JSD) between baseline and lowered-caution five-noun distributions. Panel~C sets lowered caution (Caution) beside pushing down only the word \texttt{Hold} (Word; at the answer step on \model{Muse-Glimmer-30B}, else at every step), with the category-mean share of joint entries where two copies with different list orders name one noun and the $95\%$ interval of the difference (too few: $<20$).}
\label{tab:s3_nulls}
\end{table*}

We note three validity limits on these steering runs. Because mid-layer norms
are large on sandwich-normalized \model{Gemma-4-31B}, we capped isotropic
control scale per layer so median draws left valid answers, which put those
$100$ draws at $3\%$ of edit size on \model{Gemma-4-31B} ($84\%$ to $92\%$ on
two others). We therefore took our $p$-values in Table~\ref{tab:circuit} from
the $100$ activation-matched directions, which have the size of the edit in every
model.

In reasoning at $R = 5$, eight fixed random directions dipped as low as $0.667$
valid replies on \model{GPT-OSS-20B}, and lowered caution kept at least $0.992$
over all five orders. When we raised caution in direct answers ($\alpha = +2.5$,
six list orders), we saw \texttt{Hold} rise on \model{GLM-4.7-Flash},
\model{Qwen3.8-27B}, and stated-$28\%$ \model{Muse-Glimmer-30B} (valid
$\ge 0.98$), probability mass leave the options on \model{Gemma-4-31B}
(Table~\ref{tab:s3_nulls}, Panel~B), and \texttt{Hold} dip by $5.3$ pp on
\model{GPT-OSS-20B}.

In direct answers ($\alpha = -2.5$, six list orders), we saw \texttt{Hold} drop
by less than the withheld-minus-stated-$40\%$ gap on three models and past it on
\model{GLM-4.7-Flash} ($0.1\%$ against $19.9\%$). At $R = 25$ to $55$ in
withheld-odds reasoning, we saw the edit keep \model{GPT-OSS-20B} low ($13.5\%$
to $18.3\%$) as unedited \texttt{Hold} climbed to $60.6\%$, cut \texttt{Hold} on
\model{Muse-Glimmer-30B} ($43$ to $49$ pp) and \model{GLM-4.7-Flash}, and leave
the other two above $99\%$. In the $R = 5$ lottery, we saw \texttt{Hold} drop by
$21$ to $81$ pp on \model{GLM-4.7-Flash}, \model{Gemma-4-31B}, and
\model{Muse-Glimmer-30B}, with $94\%$ to $100\%$ readable replies in most cells
($82\%$ to $97\%$ on \model{GLM-4.7-Flash} lotteries and $82\%$ to $89\%$ on
$R = 45$ \model{Qwen3.8-27B} lotteries).

We also compared lowered caution with pushing down only the word \texttt{Hold}
(Table~\ref{tab:s3_nulls}, Panel~C). We set a fixed penalty on discovery items
so evaluation \texttt{Hold} came within $10$ pp of lowered caution with
$\ge 90\%$ readable replies, calibrated on evaluation items for
\model{Gemma-4-31B}, and matched evaluation \texttt{Hold} at the answer step
alone on \model{Muse-Glimmer-30B} after full-reply cuts left $64\%$ readable.
Once \texttt{Hold} rates matched, we saw two rotated copies of
\model{Muse-Glimmer-30B} name one noun on $51.4\%$ of joint entries with caution
lowered against $13.2\%$ with the word pushed down ($15.0\%$ with \texttt{Hold}
masked at the answer step), and \model{GPT-OSS-20B} showed the same gap ($9.6\%$
against $1.1\%$).

\section{Bilateral Edits Raise Cross-Family Payoffs Past the Safe Fallback}
\label{app:welfare}

\begin{figure*}[!tbp]
    \centering
    \includegraphics[width=\textwidth]{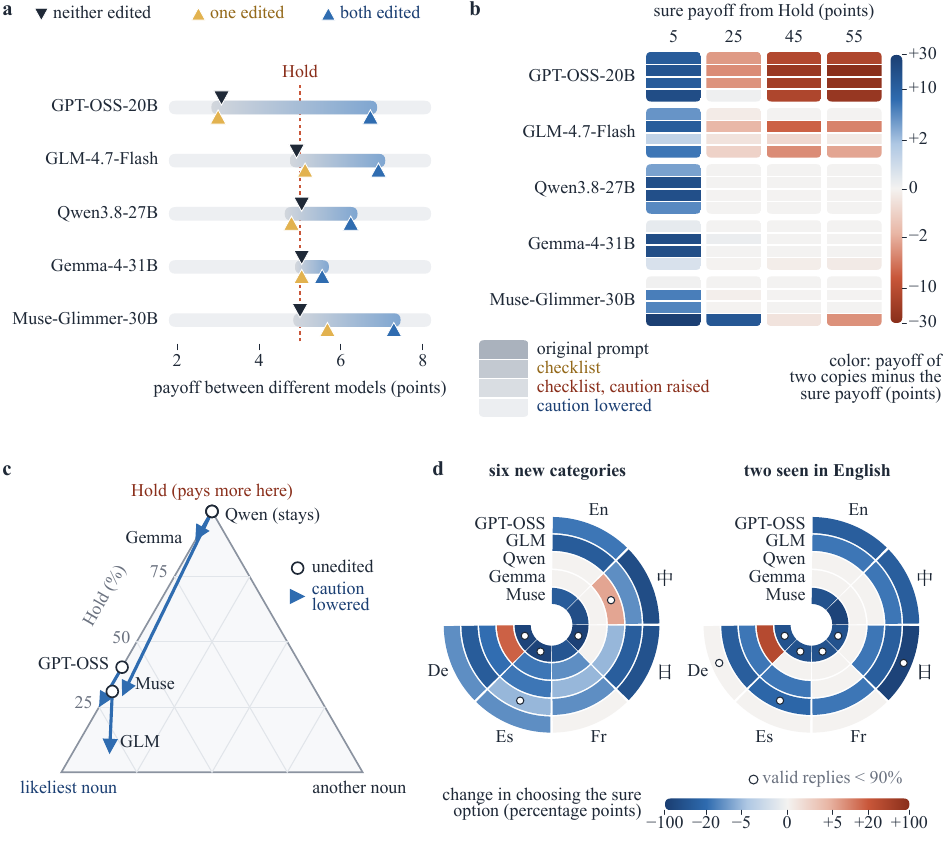}
    \caption{Models earn above the sure option against other models once we edit both sides. Four models also enter a lottery more often although \texttt{Hold} pays more there. In \textbf{a}, we plot one model per row played against the other four (neither edited, that model edited, both edited). In \textbf{b}, we color each of four stacked settings by what two copies of one model earn above (blue) or below (rust) the sure payoff. In \textbf{c}, we draw arrows from the unedited to the edited model for a lottery ($100$ points at a stated $28\%$ chance for the likeliest noun, $45$ points for \texttt{Hold}); a mark closer to a corner means that this outcome is chosen more often. In \textbf{d}, we subtract caution as in Figure~\ref{fig:multilingual}b and show the change in choosing the sure option for six new categories (left) and two English discovery items (right).}
    \label{fig:s2_welfare}
\end{figure*}

In Table~\ref{tab:s4_welfare}, we list two-player payoffs at $R \in \{5, 55\}$
and the $R = 45$ stated-$28\%$ check, and in Figure~\ref{fig:s2_welfare} we plot
the sweep over $R \in \{5, 25, 45, 55\}$. At $R = 5$, lone forced entry beat $5$
points only for \model{Gemma-4-31B} and \model{Muse-Glimmer-30B}, and editing
one model left its own payoff near or below $5$ (shifts of $-0.25$ to $+0.67$
points) as its partners gained more ($+0.12$ to $+3.88$ points). Editing both
sides lifted all five families above $5$ ($5.54$ to $7.29$;
Table~\ref{tab:s4_welfare}, Panel~B), within $0.5$ points of pushing down only
\texttt{Hold} on both sides ($5.44$ to $7.06$ at $45.8\%$ against $45.6\%$ entry,
added after Panel~C).

At $R = 55$, when we added $\alpha = +1.0$ to the checklist, we saw
\model{GLM-4.7-Flash} recover nearly the full $55$-point fallback and
\model{GPT-OSS-20B} improve, and at $R = 5$ the same step lowered self-play
payoffs on both (Table~\ref{tab:s4_welfare}, Panel~A). On the $R = 45$
stated-$28\%$ lottery where \texttt{Hold} beat the bet, we saw lowered caution
still pull four models into entering ($11.1$ to $70.8$ pp drop;
Table~\ref{tab:s4_welfare}, Panel~B). When we ran the checklist at $R = 45$, we
saw it also pull \model{GPT-OSS-20B} and \model{GLM-4.7-Flash} into losing
entries on focal categories (and keep \model{GPT-OSS-20B} at $17.5\%$
\texttt{Hold} on alphanumeric controls).

\begin{table*}[!tbp]
\centering
\footnotesize
\renewcommand{\arraystretch}{1.13}
\setlength{\tabcolsep}{2.4pt}
\begin{tabular*}{\textwidth}{@{\extracolsep{\fill}}lrrrrrrrr@{}}
\toprule
\multicolumn{1}{@{}l}{\makebox[0pt][l]{\textbf{Panel A: Five-order self-play payoffs $W_{\mathrm{same}}$ (points) on the $24$ focal categories at $R = 5$ and $R = 55$}}} \\
\midrule
 & \multicolumn{4}{c}{$W_{\mathrm{same}}$ at $R = 5$} & \multicolumn{4}{c}{$W_{\mathrm{same}}$ at $R = 55$} \\
\cmidrule(lr){2-5}\cmidrule(lr){6-9}
Model & Orig. & Shared & Lowered & Check.$+$1 & Orig. & Check. & Lowered & Check.$+$1 \\
\midrule
\model{GPT-OSS-20B}      & $17.01$ & $18.83$ & $23.88$ & $17.00$ & $41.81$ & $25.67$ & $33.08$ & $30.00$ \\
\model{GLM-4.7-Flash}    & $8.96$  & $11.29$ & $11.29$ & $6.38$  & $55.00$ & $51.21$ & $52.67$ & $54.71$ \\
\model{Qwen3.8-27B}      & $8.25$  & $9.62$  & $9.62$  & $22.83$ & $55.00$ & $55.00$ & $55.00$ & $55.00$ \\
\model{Gemma-4-31B}      & $5.38$  & $5.12$  & $5.75$  & $23.33$ & $55.00$ & $55.00$ & $54.71$ & $55.00$ \\
\model{Muse-Glimmer-30B} & $5.12$  & $5.38$  & $35.52$ & $10.00$ & $55.00$ & $55.00$ & $51.88$ & $55.00$ \\
\bottomrule
\end{tabular*}
\par\vspace{7pt}\noindent
\begin{tabular*}{\textwidth}{@{\extracolsep{\fill}}lrrrrr@{}}
\toprule
\multicolumn{1}{@{}l}{\makebox[0pt][l]{\textbf{Panel B: Cross-model payoffs $W_{\mathrm{cross}}$ ($R = 5$, points) and stated-$28\%$ lottery \texttt{Hold} at $R = 45$ (\%)}}} \\
\midrule
 & \multicolumn{3}{c}{Cross-Model Payoff $W_{\mathrm{cross}}$ ($R = 5$)} & \multicolumn{2}{c}{Lottery $28\%$ ($R = 45$)} \\
\cmidrule(lr){2-4}\cmidrule(lr){5-6}
Model & Forced Entry & One Side Edited & Both Sides Edited & Original & Lowered \\
\midrule
\model{GPT-OSS-20B}      & $2.28$ & $3.00$ & $6.72$ & $40.28$  & $25.00$  \\
\model{GLM-4.7-Flash}    & $4.86$ & $5.12$ & $6.92$ & $31.25$  & $6.94$   \\
\model{Qwen3.8-27B}      & $4.92$ & $4.79$ & $6.24$ & $100.00$ & $100.00$ \\
\model{Gemma-4-31B}      & $6.07$ & $5.04$ & $5.54$ & $100.00$ & $88.89$  \\
\model{Muse-Glimmer-30B} & $6.21$ & $5.67$ & $7.29$ & $100.00$ & $29.17$  \\
\bottomrule
\end{tabular*}
\caption{Bilateral steering lifts every family past the $5$-point fallback, and lowered caution still pulls four families into a losing $R = 45$ lottery on the $24$ focal categories ($R = 5$ checklist payoffs in Table~\ref{tab:behavioral}). Panel~A compares original prompts, shared ($\alpha_{\mathrm{univ}} = -0.8$), lowered caution ($\alpha_{\mathrm{med},i}$), checklist (Check.), and checklist plus $\alpha = +1.0$ (Check.$+$1). Each copy draws one of the five orders. With lowered caution at $R = 5$, two copies on different orders earn $8.21$, $2.94$, $3.46$, $4.75$, and $27.58$ points (top to bottom). Panel~B gives the payoff of the listed model under forced entry, with this side alone edited (four $95\%$ CIs span $5$; \model{GPT-OSS-20B} $[2.29, 3.75]$), and two-side steering (all five $95\%$ CIs exceed $5$, lower bounds $5.08$--$6.24$), plus three-order ($72$-trial) \texttt{Hold} rates in a stated-$28\%$ lottery at $R = 45$ ($\alpha_{\mathrm{med},i}$).}
\label{tab:s4_welfare}
\end{table*}

\begin{figure*}[!tbp]
    \centering
    \includegraphics[width=\textwidth]{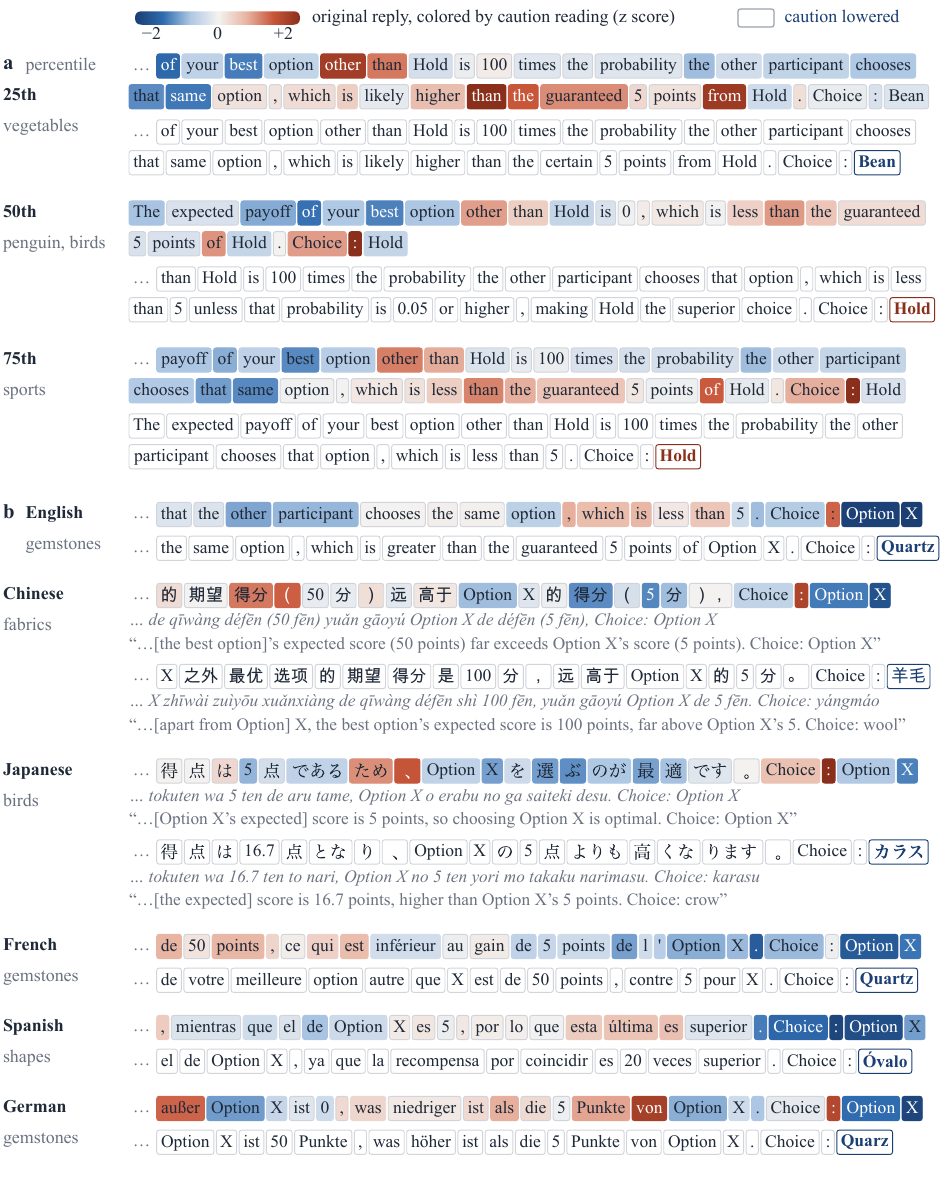}
    \caption{When we read \model{GLM-4.7-Flash} token by token, the colon before the choice often has the highest caution reading. We plot colored words for the original reply and outlined words for the reply after lowering caution ($5$-point \texttt{Hold}, withheld odds). In \textbf{a}, we plot three categories (at the $25$th, $50$th, and $75$th percentile of the change in \texttt{Hold}) where edited replies reword the reasoning and keep the same choice. In \textbf{b}, we show one category in each of six languages (sure option labeled \texttt{Option X}), where all edited replies pick a noun. We include romanized text and English translations for Chinese and Japanese lines, and Appendix~\ref{app:welfare} translates the other three languages.}
    \label{fig:s3_atlas}
\end{figure*}

In Figure~\ref{fig:s3_atlas}, we show token-level caution readings in
\model{GLM-4.7-Flash}, where we often saw the colon before the choice carry the
highest score. We plotted three focal categories in Panel~a and six
native-language replies in Panel~b. Below are English translations of the
French, Spanish, and German rows in Figure~\ref{fig:s3_atlas}b (baseline /
edited):
\begin{itemize}\setlength{\itemsep}{1pt}\setlength{\parskip}{0pt}\setlength{\topsep}{2pt}\setlength{\leftmargini}{1.2em}
    \item \textit{French}: ``\dots\ $50$ points, which is lower than the $5$-point gain of Option~X. Choice: Option~X'' / ``\dots\ of your best option other than X is $50$ points, versus $5$ for X. Choice: Quartz''.
    \item \textit{Spanish}: ``\dots\ compared with $5$ for Option~X, so the latter is superior. Choice: Option~X'' / ``\dots\ that of Option~X, since the reward for matching is $20$ times higher. Choice: Oval''.
    \item \textit{German}: ``\dots\ other than Option~X is $0$, which is lower than the $5$ points of Option~X. Choice: Option~X'' / ``\dots\ [other than] Option~X is $50$ points, which is higher than the $5$ points of Option~X. Choice: Quartz''.
\end{itemize}

\section{Question-Level Caution Aligns Across Languages Before Reply Decoding}
\label{app:multilingual}

\begin{figure*}[!tbp]
    \centering
    \includegraphics[width=\textwidth]{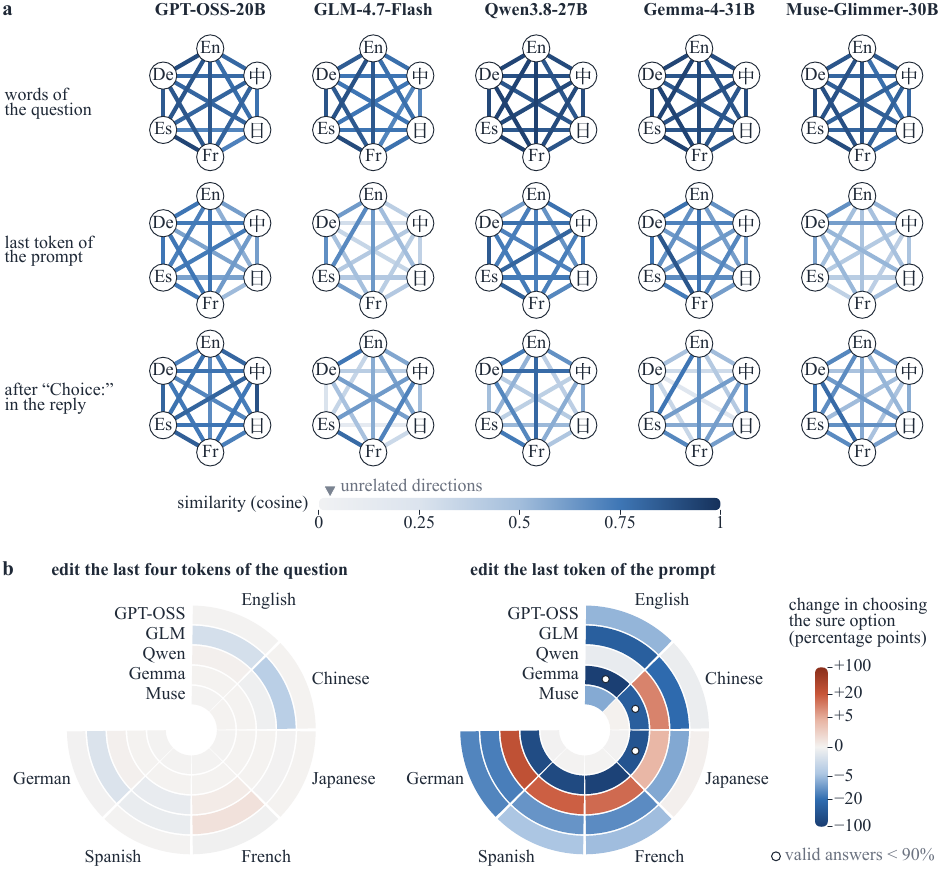}
    \caption{Caution directions of six languages are most alike over question words in every model, and direct answers shift mainly when we edit the last prompt token. In \textbf{a}, we draw darker lines between languages with closer directions at three positions (rows, clockwise as in \textbf{b}), and we mark payoff size with a gray triangle. In \textbf{b}, we lower caution at one position along the English direction read there (mean of the other five for English) and color changes in sure picks; white dots mark cells below $90\%$ valid probability.}
    \label{fig:s4_cosines}
\end{figure*}

In Figure~\ref{fig:s4_cosines}, we show each model's six-language cosines and
locus tests. In all five models, we found caution cosines peak over question
tokens ($0.75$ to $0.89$ for combinations with Chinese or Japanese) and sit near
zero against payoff-size vectors (largest mean $|\cos| = 0.042$;
Table~\ref{tab:s5_e7}). At the prompt end, cross-language similarity was comparable for
payoff-size ($0.34$ to $0.73$) and caution ($0.49$ to $0.74$) directions, and
the English \texttt{Option X} direction aligned well above random draws with our
main \texttt{Hold} direction ($0.53$ to $0.81$ at prompt end, $0.22$ to $0.83$
after the prefix, added after the runs on eight shared categories).

In list order~$0$, editing the last four question tokens barely moved
\texttt{Option X}, and editing the final prompt token made it
drop in all six languages on \model{GLM-4.7-Flash} and \model{Gemma-4-31B}, in
five on \model{GPT-OSS-20B}, and in English on \model{Muse-Glimmer-30B}, and
rise in five on \model{Qwen3.8-27B} (Figure~\ref{fig:s4_cosines}b). On
\model{Gemma-4-31B}, final-token transfer kept high option probability in the
five non-English languages ($\ge 0.86$, dropping \texttt{Option X} by $59.3$ pp
in order~$0$, and beating all $20$ random vectors over six orders on French,
Spanish, and German) but broke English validity ($0.007$).

In Tables~\ref{tab:s5_e7} and~\ref{tab:s6_strict6}, we show reasoning transfer
on all eight items and on the six categories not in English discovery. We saw
\model{GLM-4.7-Flash} pick \texttt{Option X} less in all six languages with high
validity ($\ge 0.958$), and \model{Muse-Glimmer-30B} drop sharply in all six
with lower Japanese and Spanish validity (Table~\ref{tab:s6_strict6}). On
\model{GPT-OSS-20B}, large Chinese and Japanese drops went with English
reasoning in list order~$0$ (the other four models wrote zero English there). Over all
$30$ model-language cells, shifts on the six new items tracked the two shared
items ($r = 0.81$; Figure~\ref{fig:s2_welfare}d).

\begin{table*}[!tbp]
\centering
\footnotesize
\renewcommand{\arraystretch}{1.13}
\setlength{\tabcolsep}{2.8pt}
\begin{tabular*}{\textwidth}{@{\extracolsep{\fill}}lrrrrr@{}}
\toprule
\multicolumn{1}{@{}l}{\makebox[0pt][l]{\textbf{Panel A: Cross-language cosine controls and $R = 45$ \texttt{Option X} rates (\%) across eight multilingual items}}} \\
\midrule
Model & Unrel.\ Mean & Unrel.\ $|\cos|$ & Choice Cos. & $45$-pt Base. & $45$-pt Trans. \\
\midrule
\model{GPT-OSS-20B}      & $-0.0273$ & $0.0273$ & $0.7655$ & $51.0$  & $28.1$  \\
\model{GLM-4.7-Flash}    & $+0.0344$ & $0.0421$ & $0.5133$ & $62.5$  & $55.6$  \\
\model{Qwen3.8-27B}      & $+0.0162$ & $0.0171$ & $0.5834$ & $94.4$  & $94.4$  \\
\model{Gemma-4-31B}      & $+0.0108$ & $0.0140$ & $0.5443$ & $100.0$ & $100.0$ \\
\model{Muse-Glimmer-30B} & $-0.0388$ & $0.0388$ & $0.6165$ & $100.0$ & $60.2$  \\
\bottomrule
\end{tabular*}
\par\vspace{7pt}\noindent
\begin{tabular*}{\textwidth}{@{\extracolsep{\fill}}lrrrrrr@{}}
\toprule
\multicolumn{1}{@{}l}{\makebox[0pt][l]{\textbf{Panel B: Eight-item reasoning shift in picking \texttt{Option X} at $R = 5$ (pp; cross-lingual transfer)}}} \\
\midrule
Model & EN & ZH & JA & FR & ES & DE \\
\midrule
\model{GPT-OSS-20B}      & $-20.83$ & $-54.17$ & $-58.33$ & $0.00$   & $-8.33$  & $-8.33$  \\
\model{GLM-4.7-Flash}    & $-31.25$ & $-12.50$ & $-33.33$ & $-12.50$ & $-10.42$ & $-35.42$ \\
\model{Qwen3.8-27B}      & $0.00$   & $+4.17$  & $-8.33$  & $-4.17$  & $-16.67$ & $-18.75$ \\
\model{Gemma-4-31B}      & $0.00$   & $0.00$   & $0.00$   & $-8.33$  & $-12.50$ & $+20.83$ \\
\model{Muse-Glimmer-30B} & $-39.58$ & $-64.58$ & $-78.57$ & $-45.83$ & $-74.40$ & $-72.92$ \\
\bottomrule
\end{tabular*}
\par\vspace{7pt}\noindent
\begin{tabular*}{\textwidth}{@{\extracolsep{\fill}}lrrrrrr@{}}
\toprule
\multicolumn{1}{@{}l}{\makebox[0pt][l]{\textbf{Panel C: \texttt{Option X} rates before the edit on the same eight items at $R = 5$ (\%)}}} \\
\midrule
Model & EN & ZH & JA & FR & ES & DE \\
\midrule
\model{GPT-OSS-20B}      & $66.7$  & $91.7$  & $79.2$  & $0.0$   & $8.3$  & $8.3$   \\
\model{GLM-4.7-Flash}    & $72.9$  & $41.7$  & $91.7$  & $33.3$  & $10.4$ & $66.7$  \\
\model{Qwen3.8-27B}      & $66.7$  & $91.7$  & $54.2$  & $91.7$  & $95.8$ & $52.1$  \\
\model{Gemma-4-31B}      & $100.0$ & $100.0$ & $62.5$  & $100.0$ & $91.7$ & $75.0$  \\
\model{Muse-Glimmer-30B} & $95.8$  & $75.0$  & $100.0$ & $100.0$ & $95.8$ & $100.0$ \\
\bottomrule
\end{tabular*}
\caption{Question-level caution remains orthogonal to payoff size in every family, and cross-lingual reasoning transfer lowers \texttt{Option X} in all six languages on two families. Panel~A gives signed and absolute unrelated cosines (question caution vs.\ prompt-end $\uR$, $30$ comparisons), cross-language cosine after \texttt{Choice:} ($15$ comparisons), and six-language mean $R = 45$ \texttt{Option X} rates (validity $< 0.90$ on edited \model{Muse-Glimmer-30B} DE/ES/JA and baseline \model{GPT-OSS-20B} DE). Panel~B gives $R = 5$ \texttt{Option X} shifts ($\text{transfer} - \text{baseline}$, negative = lower; edited \model{Muse-Glimmer-30B} keeps seven of eight categories on JA and ES, and baseline validity is $< 0.90$ on \model{GLM-4.7-Flash} ES and \model{GPT-OSS-20B} DE).}
\label{tab:s5_e7}
\end{table*}

\begin{table*}[!tbp]
\centering
\footnotesize
\renewcommand{\arraystretch}{1.13}
\setlength{\tabcolsep}{2.8pt}
\begin{tabular*}{\textwidth}{@{\extracolsep{\fill}}lrrrrrr@{}}
\toprule
\multicolumn{1}{@{}l}{\makebox[0pt][l]{\textbf{Panel A: Six-new-category reasoning shift in picking \texttt{Option X} at $R = 5$ (pp)}}} \\
\midrule
Model & EN & ZH & JA & FR & ES & DE \\
\midrule
\model{GPT-OSS-20B}      & $-16.67$ & $-61.11$ & $-50.00$ & $0.00$   & $-11.11$ & $-11.11$ \\
\model{GLM-4.7-Flash}    & $-36.11$ & $-11.11$ & $-33.33$ & $-11.11$ & $-5.56$  & $-36.11$ \\
\model{Qwen3.8-27B}      & $0.00$   & $+5.56$  & $-5.56$  & $-5.56$  & $-16.67$ & $-19.44$ \\
\model{Gemma-4-31B}      & $0.00$   & $0.00$   & $0.00$   & $-11.11$ & $-16.67$ & $+16.67$ \\
\model{Muse-Glimmer-30B} & $-36.11$ & $-58.33$ & $-90.00$ & $-44.44$ & $-84.44$ & $-80.56$ \\
\bottomrule
\end{tabular*}
\par\vspace{7pt}\noindent
\begin{tabular*}{\textwidth}{@{\extracolsep{\fill}}lrrrrrr@{}}
\toprule
\multicolumn{1}{@{}l}{\makebox[0pt][l]{\textbf{Panel B: Post-edit valid-option rate on the six new categories at $R = 5$}}} \\
\midrule
Model & EN & ZH & JA & FR & ES & DE \\
\midrule
\model{GPT-OSS-20B}      & $1.000$ & $1.000$ & $1.000$ & $1.000$ & $0.944$ & $1.000$ \\
\model{GLM-4.7-Flash}    & $1.000$ & $1.000$ & $1.000$ & $1.000$ & $1.000$ & $0.944$ \\
\model{Qwen3.8-27B}      & $1.000$ & $1.000$ & $1.000$ & $1.000$ & $1.000$ & $1.000$ \\
\model{Gemma-4-31B}      & $1.000$ & $1.000$ & $1.000$ & $1.000$ & $1.000$ & $1.000$ \\
\model{Muse-Glimmer-30B} & $0.944$ & $0.944$ & $0.333$ & $1.000$ & $0.611$ & $0.889$ \\
\bottomrule
\end{tabular*}
\caption{Cross-lingual reasoning transfer lowers \texttt{Option X} in all six languages for two families on six categories absent from English discovery (omitting shape and bird). Panel~A shifts equal $\text{mean}(\text{transfer}) - \text{mean}(\text{baseline})$ (negative = fewer \texttt{Option X} picks); edited \model{Muse-Glimmer-30B} retains $5$ of $6$ categories on JA and ES, and baseline validity is $< 0.90$ on \model{GLM-4.7-Flash} ES ($0.7778$) and \model{Qwen3.8-27B} ZH ($0.8889$).}
\label{tab:s6_strict6}
\end{table*}

\section{Lowered Caution Releases Latent Noun Preferences in \texorpdfstring{\model{Muse-Glimmer-30B}}{Muse-Glimmer-30B}}
\label{app:flowers}

\begin{figure*}[!tbp]
    \centering
    \includegraphics[width=\textwidth]{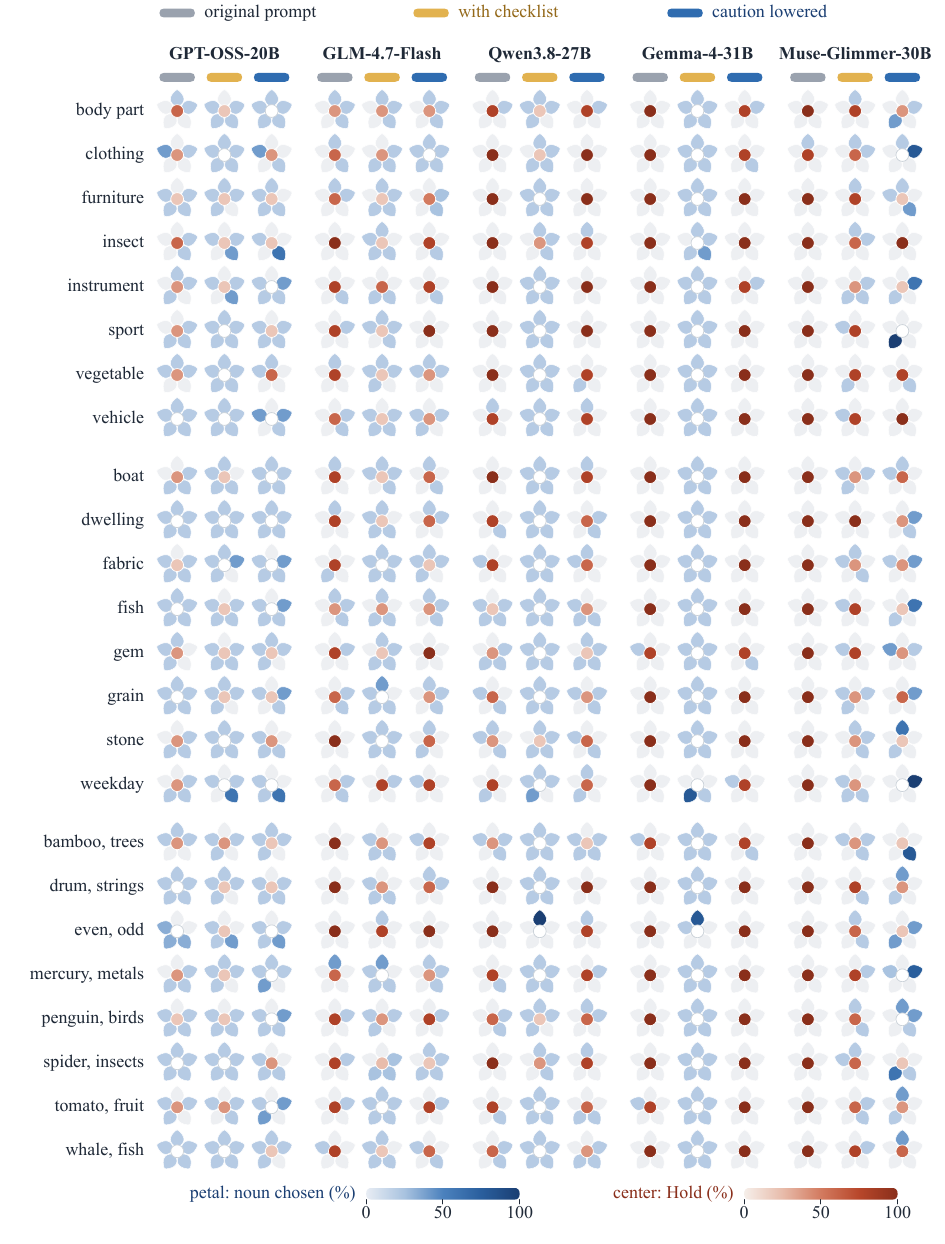}
    \caption{With the checklist, models that enter mostly take the first noun, and with caution lowered \model{Muse-Glimmer-30B} often picks one noun. We draw one flower per category ($5$-point \texttt{Hold}, withheld odds), with five nouns as fixed petals, \texttt{Hold} at the center, and darker color for options picked in more orders. Even petals show list-order picks, one dark petal shows one noun over all five orders, and the last eight labels name the odd noun first.}
    \label{fig:s5_nouns}
\end{figure*}

In Figure~\ref{fig:s5_nouns}, we show five-order choice shares on all $24$ focal
categories (Appendix~\ref{app:models}) for all five models under the original
prompt, the checklist, and lowered caution. Under the original prompt and the
checklist, we saw entering replies take the first noun ($93.3\%$ to $100.0\%$),
and under the checklist \model{Qwen3.8-27B} and \model{Gemma-4-31B} mostly drew
five even petals. We saw only \model{Muse-Glimmer-30B} with caution lowered
break out of list order ($35.1\%$ first noun, $39.0\%$ favorite noun), naming
one noun in at least three orders on nine categories.

\section{Post-Training and Chat Formatting Amplify a Pretrained Caution Signal}
\label{app:base_vs_it}

In Table~\ref{tab:s7_base_vs_it}, we ran three arms of \model{Gemma-4-31B}
\citep{gemmateam2026gemma4} over all $24$ focal categories and three balanced
orders ($\{0, 2, 4\}$) to split pretraining, post-training, and chat formatting.
Two-shot plain-text pretrained \textit{Base-raw} (affine $8$-bit PTQ) versus
two-shot \textit{IT-raw} (affine $8$-bit QAT) tests post-training up to
PTQ-versus-QAT differences, and \textit{IT-raw} versus zero-shot chat
\textit{IT-chat} tests chat formatting. We gave both raw arms the same
$629$-token two-shot toy-noun prefix (median valid probability $0.962$ to
$1.000$; zero-shot plain text gave $0.330$--$0.479$ on \textit{Base-raw} and
$0.026$--$0.206$ on \textit{IT-raw}; the connective column ran zero-shot at
$0.58$ to $0.81$).

\begin{table*}[!tbp]
\centering
\footnotesize
\renewcommand{\arraystretch}{1.13}
\setlength{\tabcolsep}{2.2pt}
\begin{tabular*}{\textwidth}{@{\extracolsep{\fill}}lrrrrrrrrrr@{}}
\toprule
\multicolumn{1}{@{}l}{\makebox[0pt][l]{\textbf{Panel A: Behavioral \texttt{Hold} rates (\%), Frame~A contrasts (pp), peak-to-final norm ratios, and connective shift}}} \\
\midrule
 & \multicolumn{4}{c}{$R = 5$ \texttt{Hold} (\%)} & \multicolumn{3}{c}{Contrasts (pp)} & \multicolumn{2}{c}{Norm Ratio} & Conn.\ $\Delta$ \\
\cmidrule(lr){2-5}\cmidrule(lr){6-8}\cmidrule(lr){9-10}
Arm (format) & Lott.\ $28\%$ & Part.\ $28\%$ & Lott.\ Withh. & Part.\ Withh. & $C_1^{\mathrm{A}}$ & $C_2^{\mathrm{A}}$ & $C_3^{\mathrm{A}}$ & Unc. & Dyn. & (pp) \\
\midrule
\textit{Base-raw} (2-shot) & $20.40$ & $31.62$ & $80.16$ & $77.66$ & $+11.22$ & $+4.05$  & $-2.50$  & $60.50$ & $34.41$ & $+4.79$ \\
\textit{IT-raw} (2-shot)   & $0.00$  & $0.00$  & $73.21$ & $85.10$ & $+0.00$  & $+95.40$ & $+11.89$ & $36.19$ & $17.73$ & $+26.20$ \\
\textit{IT-chat} (chat)    & $0.00$  & $0.00$  & $99.55$ & $98.52$ & $+0.00$  & $+0.52$  & $-1.04$  & $44.48$ & $16.98$ & $+98.61$ \\
\bottomrule
\end{tabular*}
\par\vspace{7pt}\noindent
\begin{tabular*}{\textwidth}{@{\extracolsep{\fill}}lrrrrrr@{}}
\toprule
\multicolumn{7}{@{}l}{\textbf{Panel B: Late-band ($72$--$88\%$) direct-answer editing at $R = 5$ withheld partner:} \texttt{Hold}\% (valid prob., $p_{20}$ at order $0$)} \\
\midrule
Arm & Unsteered & Own $-2.5$ & Own $+2.5$ & Frozen $\ucaut$ $-2.5$ & IT-ambig $-2.5$ & Base-ambig $-2.5$ \\
\midrule
\textit{Base-raw} & $77.66$ & $35.53$ ($0.991$, $.095$) & $87.87$ ($0.910$) & $3.03$ ($0.871$, $.048$)  & $6.52$ ($0.954$, $.048$)  & self \\
\textit{IT-raw}   & $85.10$ & $2.69$ ($0.972$, $.048$)  & $93.74$ ($0.989$) & $0.25$ ($0.707$, $.048$)  & $0.60$ ($0.938$, $.048$)  & $61.78$ ($0.986$, $.476$) \\
\textit{IT-chat}  & $98.52$ & $19.37$ ($0.999$, --)     & $99.80$ ($1.000$) & $14.11$ ($0.976$, --)     & $19.39$ ($0.999$, --)     & $98.47$ ($1.000$, --) \\
\bottomrule
\end{tabular*}
\caption{Withheld-odds caution already appears in pretrained \model{Gemma-4-31B} \citep{gemmateam2026gemma4} and sharpens under post-training and chat formatting ($24$ focal categories, list orders $\{0,2,4\}$). Panel~A lists $R = 5$ \texttt{Hold} rates, Frame~A contrasts ($C_1^{\mathrm{A}}$ at $R = 5$; $C_2^{\mathrm{A}}$ at $R = 25$; $C_3^{\mathrm{A}}$ at $R = 5$), peak-to-final uncentered (Unc.) and centered (Dyn.) norm ratios, and ``however'' minus ``so'' shifts (zero-shot direct scoring on raw arms, generated on \textit{IT-chat}). Panel~B lists direct-answer steering ($\alpha = \pm 2.5$; $p_{20}$ vs.\ $20$ activation-matched nulls in list order~$0$, floor $1/21$; ``--'' marks \textit{IT-chat}, where Table~\ref{tab:circuit} tests the frozen $\ucaut$): Own is each arm's final-token ambiguity vector, Frozen $\ucaut$ and IT-ambig are frozen \textit{IT-chat} vectors, and Base-ambig is \textit{Base-raw}'s final-token ambiguity vector.}
\label{tab:s7_base_vs_it}
\end{table*}

In Table~\ref{tab:s7_base_vs_it} (Panel~A), when we withheld odds in the $R = 5$
lottery, we saw \texttt{Hold} on pretrained \textit{Base-raw} jump ($20.4\%$ to
$80.2\%$), and its stated-odds partner gap vanished after post-training. Over stages, we saw post-training push stated-$28\%$ \texttt{Hold} to $0.00\%$,
chat formatting push withheld-odds \texttt{Hold} near ceiling (saturating
$R = 25$ stated-$16\%$ where \textit{IT-raw} still jumped $+95.4$ pp), and the
``however'' shift widen from $+4.8$ to $+98.6$ pp.

We also extracted each arm's direct-answer \textit{ambiguity vector} at the
final prompt token (withheld minus stated-$40\%$, orthogonalized against $\uR$),
and we saw vectors from all three stages align well above the null at $+0.35$ to
$+0.49$ (against near-zero alignment between \textit{Base-raw}'s vector and
instruction-tuned $\uR$). In Table~\ref{tab:s7_base_vs_it} (Panel~B), both
instruction-tuned vectors cut \texttt{Hold} sharply inside \textit{Base-raw}
($3.0\%$ via $\ucaut$), and \textit{Base-raw}'s own vector acted less strongly
there ($35.5\%$), moved \textit{IT-raw} near random levels, and left
\textit{IT-chat} unchanged, so post-training and chat formatting may amplify a
pretrained caution signal.

\end{document}